\documentclass[journal]{IEEEtran}

\usepackage{booktabs}
\usepackage{amsmath,amssymb}

\usepackage{array}

\usepackage{cite}
\usepackage{graphicx}

\usepackage[table]{xcolor}

\usepackage{tikz-cd}
\usetikzlibrary{arrows.meta,calc}

\definecolor{TableNavy}{HTML}{101C2B}
\definecolor{TableTeal}{HTML}{279A9A}
\definecolor{TableCoral}{HTML}{D9573D}
\definecolor{TableGrid}{HTML}{D8DEE7}

\usepackage[normalem]{ulem}
\usepackage{booktabs}

\ifCLASSINFOpdf
\else
\fi
\begin{document}

\title{PhyMulti3D: Physics-Guided Multimodal 3D Reconstruction via Explicit Radar-Camera Geometric Association}


\author{Chi-Shiang~Gau,
        Konstantinos~D.~Polyzos,
        Amirhosein~Javadi,
        and~Tara~Javidi%
\thanks{The authors are with the Department of Electrical and Computer
Engineering, University of California San Diego, La Jolla, CA 92093 USA
(e-mail: cgau@ucsd.edu; kpolyzos@ucsd.edu; amjavadi@ucsd.edu;
tjavidi@ucsd.edu).}%
}


\maketitle



\IEEEpeerreviewmaketitle

\begin{abstract}

Dense and reliable depth is essential for 3D scene understanding in intelligent vehicles and provides geometric conditioning for novel-view synthesis (NVS) from limited observations. However, recovering dense depth from a single image and sparse automotive range measurements remains challenging due to sparsity, noise, and multipath interference, particularly in radar. We propose PhyMulti3D, a training-free, physics-guided framework that reconstructs depth from a single image and sparse radar or LiDAR measurements through explicit geometric modeling rather than a trained network. PhyMulti3D filters sparse measurements, partitions the scene into semantic segments, and fits class-specific geometric priors using positivity-constrained planes or constant-depth models, which it then refines through a segmentation-gated local Gaussian process using only measurements from the same segment. We evaluate PhyMulti3D on 50 autonomous driving scenes from the View of Delft dataset, assessing both raw depth accuracy and downstream NVS quality. It achieves mean absolute errors (MAEs) of $5.42$ m with radar and $3.08$ m with only 1,000 LiDAR points per scene, reducing the MAE relative to RadarCamDepth and CompletionFormer by $7.7\%$ and $44.4\%$ with radar and by $54.2\%$ and $17.3\%$ with sparse LiDAR. For the downstream task of NVS, conditioning the GEN3C video diffusion model on its geometry improves PSNR and SSIM by $22.8\%$ and $11.7\%$ and reduces LPIPS, FID, and temporal LPIPS by $32.3\%$, $58.8\%$, and $61.5\%$, respectively, compared with monocular depth conditioning. Furthermore, we show that using only a single image and sparse radar measurements, PhyMulti3D outperforms NVS conditioning on ten multi-view RGB images collected across space and time.


\end{abstract}


\section{Introduction}
\label{sec:intro}

Reliable 3D scene understanding is central to intelligent vehicles, supporting obstacle avoidance, free-space estimation, and sensor fusion, as well as the simulation and data generation enabled by novel-view synthesis (NVS). Neural scene representations such as Neural Radiance Fields~\cite{mildenhall2021nerf} and 3D Gaussian Splatting~\cite{kerbl20233d} have made such reconstruction practical when sufficient multi-view imagery is available, and video diffusion models now synthesize novel views even from a single input image~\cite{ren2025gen3c}. In such sparse-view and single-view settings, accurate depth provides valuable geometric initialization or conditioning, particularly for point-based scene representations and geometry-conditioned video diffusion; inaccurate depth instead leads to distorted object shapes, inconsistent occlusions, and artifacts in the synthesized views. Recovering dense and reliable depth, however, remains difficult when only a single camera image and a sparse scan from an onboard range sensor are available.

Image-guided depth completion addresses this problem by densifying sparse range measurements with visual cues, from sparse-to-dense regression~\cite{ma2018sparse} and spatial propagation networks~\cite{park2020nonlocal} to convolution--transformer architectures such as CompletionFormer~\cite{zhang2023completionformer}. These methods typically rely on the dense and relatively accurate measurements obtained by LiDAR rather than on low-cost, fast-response automotive radar. Radar is attractive for vehicles because it is inexpensive and robust to adverse weather and low light, but its sparse coverage, coarse angular resolution, and multipath ghost returns make dense depth recovery considerably harder. These challenges are compounded in urban driving, where scenes combine long sensing ranges, extensive road and building surfaces, thin road users, frequent occlusions, and adjacent objects separated by only a few pixels. Integrating such sparse radar measurements with a single image is the central focus of this work. Radar--camera depth estimation has been investigated through learned depth expansion~\cite{lin2020depth,long2021radar}, feature fusion~\cite{singh2023depth,wang2025tacodepth}, and metric or semantic supervision~\cite{li2024radarcam,li2024semanticguided,li2024sparsebeatsdense}. Despite these advances, existing methods learn the mapping to dense depth from large training sets, and nothing in the learned mapping explicitly constrains large surfaces such as roads and building walls to be planar, or prevents measurements from mixing across object boundaries.

In this paper, we propose PhyMulti3D, a physics-guided multimodal framework for dense depth estimation from a single image and sparse radar or LiDAR measurements. Unlike the state-of-the-art end-to-end depth predictors~\cite{zhang2023completionformer,li2024radarcam,wang2025tacodepth}, PhyMulti3D explicitly incorporates geometric constraints and segment-level separation into depth reconstruction. It first suppresses unreliable range measurements through global spatial filtering and local consistency checks. An off-the-shelf segmentation network partitions the image into regions, within which class-specific geometric priors are estimated using positivity-constrained inverse-depth planes or constant-depth models. Finally, a segmentation-gated local Gaussian process refines the details within each segment. We evaluate PhyMulti3D through both depth estimation accuracy and downstream novel-view synthesis.

This work builds on our recent investigations of Gaussian processes for sparse-measurement reconstruction, which demonstrated their effectiveness in training-free radio-frequency field reconstruction~\cite{gau2026active}, localized angular-domain depth estimation from sparse radar or LiDAR for novel-view synthesis~\cite{javadi2026single}, and multimodal Gaussian splatting initialization~\cite{gau2026multimodalgs}. Unlike these approaches, which use a flat prior, PhyMulti3D models residuals relative to class-specific geometric priors and restricts each correction to a single segment.

Our main contributions are summarized as follows:
\begin{itemize}
    \item We introduce \textbf{PhyMulti3D}, a physics-guided framework for dense depth recovery from a single image and sparse radar or LiDAR measurements. It combines (i) complementary global and local outlier rejection that suppresses multipath and ghost returns (Sections~\ref{sec:method:prefilter} and~\ref{sec:method:localoutliers}); (ii) class-specific geometric priors fitted in inverse depth under a positivity constraint that guarantees valid depth over each planar segment (Sections~\ref{sec:method:groups} and~\ref{sec:method:constrainedfit:core}); and (iii) a segmentation-gated local Gaussian process that refines the priors within each segment (Section~\ref{sec:method:gp}).

    \item We conduct extensive experiments on the View of Delft dataset, showing that PhyMulti3D achieves lower depth estimation error than the recent depth completion methods RadarCamDepth and CompletionFormer with both radar and sparse LiDAR input, and halves the error of the flat-prior local GP of our earlier work~\cite{javadi2026single} with radar while performing comparably to it on sparse LiDAR. Ablation and robustness studies show that each component contributes to the final accuracy and that the method degrades gracefully under measurement noise and gross outliers.

    \item We demonstrate how PhyMulti3D provides reliable geometric conditioning for the GEN3C video diffusion model, enabling novel-view synthesis from only a single image and sparse radar measurements. It substantially outperforms conditioning on monocular depth estimates and even on ten multi-view RGB images.
\end{itemize}


Section~\ref{sec:preliminaries} formulates the problem; Section~\ref{sec:method} presents the method; Sections
\ref{sec:experiments} and~\ref{sec:ablation} report results and
ablation and robustness studies; Section~\ref{sec:conclusion} concludes.

\section{Problem Formulation}
\label{sec:preliminaries}

Given a reference image, camera intrinsics,
target camera transformations, and a sparse set of range measurements, this paper aims to
(i) reconstruct an accurate and reliable dense depth map; and (ii) use the reconstructed depth to provide geometric conditioning for a pretrained video diffusion
model and evaluate the resulting improvement in NVS
performance. 

In the next section, we describe our proposed PhyMulti3D, a physics-guided depth estimation method that combines image information with range-sensor
measurements to construct more reliable scene geometry.
Then, we demonstrate in Section~\ref{sec:experiments:quantitative_NVS} how the resulting depth maps can improve the NVS performance of the pretrained GEN3C video diffusion model through better geometric conditioning, while keeping the rendering pipeline and generative model unchanged.

\section{Proposed Method}
\label{sec:method}

\subsection{Overview}
\label{sec:method:overview}

Given a single RGB image and a sparse point cloud from either a radar or
LiDAR scan, our goal is to produce a dense per-pixel depth map without
learning this mapping end-to-end. Sparse automotive range data pose
three challenges: \emph{sparsity}, which leaves most pixels, and often
most of an object, without a direct measurement; \emph{multipath and
ghost returns}, which report points away from any real surface,
particularly for radar; and \emph{coarse angular resolution}, which can
associate returns near object boundaries with a neighboring object. We
address sparsity with geometric priors that require few points and a
Gaussian process correction designed for small, irregular
neighborhoods; multipath and ghost returns with complementary global
and local outlier rejection; and coarse angular resolution by eroding
each segment mask before fitting and by restricting the residual
correction to measurements from the same segment.

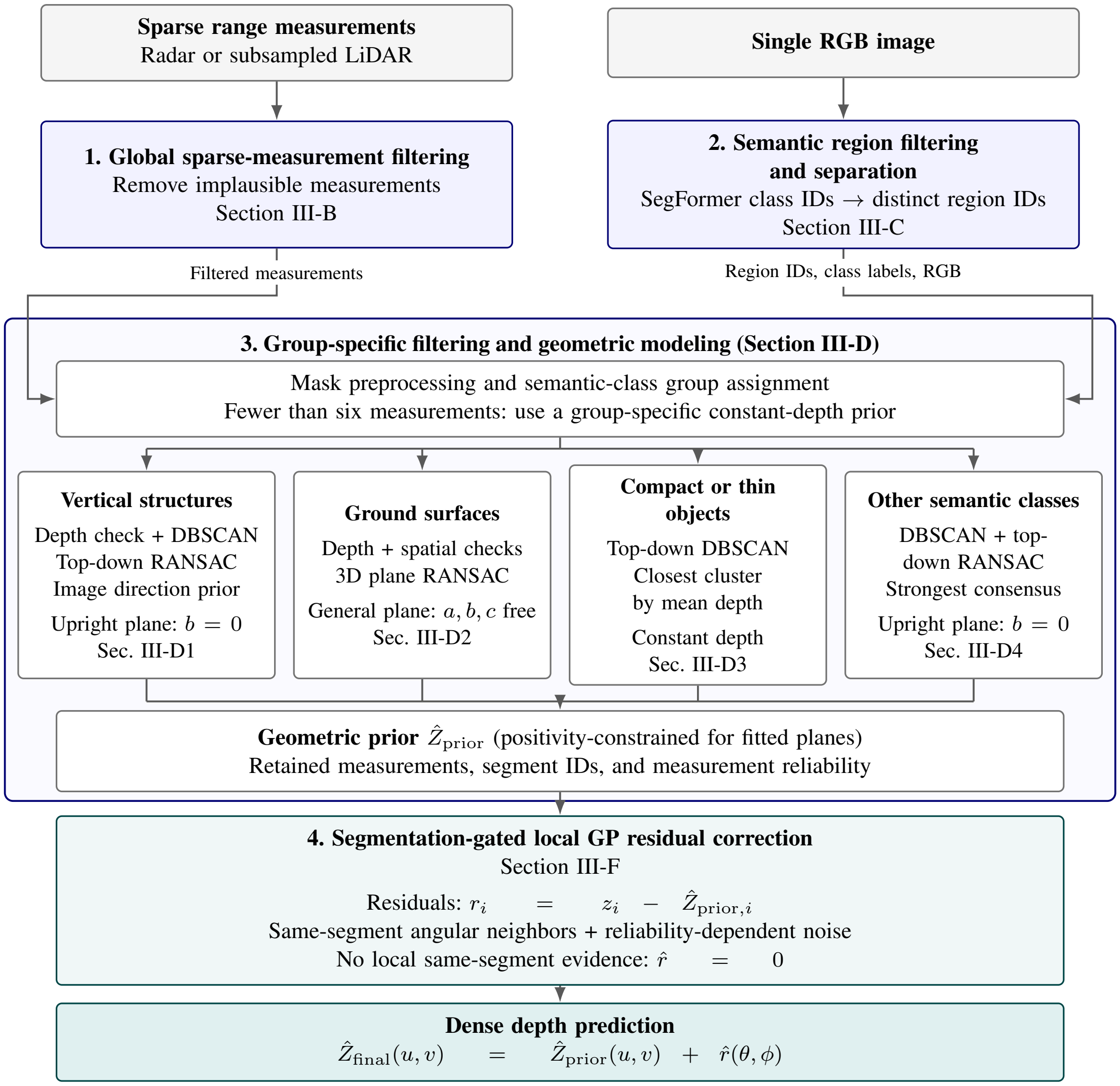
\begin{figure*}[!t]
\centering
\begin{tikzpicture}[
  font=\normalfont\fontsize{8.5}{10.5}\selectfont,
  box/.style={draw=black!55, rounded corners=2pt, line width=0.6pt,
    align=center, inner sep=5pt},
  input/.style={box, fill=black!4, minimum height=0.9cm, text width=5.8cm},
  stage/.style={box, fill=blue!5, draw=blue!45!black,
    text width=5.8cm, minimum height=1.65cm},
  group/.style={box, fill=white, text width=3.0cm, minimum height=2.7cm,
    font=\normalfont\fontsize{8}{10}\selectfont},
  flow/.style={-{Latex[length=2mm]}, line width=0.7pt, draw=black!65},
  wire/.style={line width=0.7pt, draw=black!65}
]
\node[input] (sparse) at (-3.7,0)
  {\textbf{Sparse range measurements}\\Radar or subsampled LiDAR};
\node[input] (image) at (3.7,0) {\textbf{Single RGB image}};

\node[stage] (global) at (-3.7,-1.85)
  {\textbf{1. Global sparse-measurement filtering}\\
   Remove implausible measurements\\Section~\ref{sec:method:prefilter}};
\node[stage] (regions) at (3.7,-1.85)
  {\textbf{2. Semantic region filtering}\\\textbf{and separation}\\
   SegFormer class IDs $\rightarrow$ distinct region IDs\\
   Section~\ref{sec:method:instseg}};
\draw[flow] (sparse) -- (global);
\draw[flow] (image) -- (regions);

\draw[rounded corners=3pt, draw=blue!45!black, fill=blue!2,
  line width=0.7pt] (-7.25,-3.6) rectangle (7.25,-9.9);
\node[align=center, font=\normalfont\fontsize{8.5}{10.5}\selectfont\bfseries] at (0,-3.95)
  {3. Group-specific filtering and geometric modeling
   (Section~\ref{sec:method:groups})};
\node[box, fill=white, text width=12.8cm, minimum height=0.9cm]
  (prepare) at (0,-4.65)
  {Mask preprocessing and semantic-class group assignment\\
   Fewer than six measurements: use a group-specific constant-depth prior};
\draw[flow] (global.south) -- (-3.7,-3.3)
  -- (-6.95,-3.3) -- (-6.95,-4.65) -- (prepare.west);
\draw[flow] (regions.south) -- (3.7,-3.3)
  -- (6.95,-3.3) -- (6.95,-4.65) -- (prepare.east);
\node[font=\normalfont\scriptsize, fill=white, inner sep=2pt]
  at (-3.7,-3.0) {Filtered measurements};
\node[font=\normalfont\scriptsize, fill=white, inner sep=2pt]
  at (3.7,-3.0) {Region IDs, class labels, RGB};

\node[group] (vertical) at (-5.4,-6.95)
  {\textbf{Vertical structures}\\[3pt]
   Depth check + DBSCAN\\Top-down RANSAC\\
   Image direction prior\\[3pt]
   Upright plane: $b=0$\\
   Sec.~\ref{sec:method:constrainedfit:wallfit}};
\node[group] (ground) at (-1.8,-6.95)
  {\textbf{Ground surfaces}\\[3pt]
   Depth + spatial checks\\3D plane RANSAC\\[3pt]
   General plane: $a,b,c$ free\\
   Sec.~\ref{sec:method:localoutliers:ground}};
\node[group] (compact) at (1.8,-6.95)
  {\textbf{Compact or thin}\\\textbf{objects}\\[3pt]
   Top-down DBSCAN\\Closest cluster by mean depth\\[3pt]
   Constant depth\\
   Sec.~\ref{sec:method:constrainedfit:person}};
\node[group] (other) at (5.4,-6.95)
  {\textbf{Other semantic classes}\\[3pt]
   DBSCAN + top-down RANSAC\\Strongest consensus\\[3pt]
   Upright plane: $b=0$\\
   Sec.~\ref{sec:method:groups:other}};
\draw[wire] (prepare.south) -- (0,-5.3);
\draw[wire] (-5.4,-5.3) -- (5.4,-5.3);
\foreach \branch in {vertical,ground,compact,other}{
  \draw[flow] (\branch.north |- 0,-5.3) -- (\branch.north);
  \draw[wire] (\branch.south) -- (\branch.south |- 0,-8.6);
}
\draw[wire] (-5.4,-8.6) -- (5.4,-8.6);
\node[box, fill=white, text width=12.8cm, minimum height=0.9cm]
  (prior) at (0,-9.25)
  {\textbf{Geometric prior $\hat{Z}_{\mathrm{prior}}$}
   (positivity-constrained for fitted planes)\\
   Retained measurements, segment IDs, and measurement reliability};
\draw[flow] (0,-8.6) -- (prior.north);

\node[box, fill=teal!6, draw=teal!55!black, text width=12.8cm,
  minimum height=1.9cm] (gp) at (0,-11.2)
  {\textbf{4. Segmentation-gated local GP residual correction}\\
   Section~\ref{sec:method:gp}\\[3pt]
   Residuals: $r_i=z_i-\hat{Z}_{\mathrm{prior},i}$\\
   Same-segment angular neighbors + reliability-dependent noise\\
   No local same-segment evidence: $\hat{r}=0$};
\draw[flow] (prior.south) -- (gp.north);
\node[box, fill=teal!12, draw=teal!55!black, text width=12.8cm,
  minimum height=0.9cm] (output) at (0,-13.05)
  {\textbf{Dense depth prediction}\\
   $\hat{Z}_{\mathrm{final}}(u,v)=\hat{Z}_{\mathrm{prior}}(u,v)
   +\hat{r}(\theta,\phi)$};
\draw[flow] (gp) -- (output);
\end{tikzpicture}
\caption{Overview of the proposed depth-completion pipeline. Global
sparse-measurement filtering and semantic region filtering and
separation run independently before group-specific processing. Each
group selects reliable measurements and constructs a geometric depth
prior. The local Gaussian process then corrects this prior using
retained measurements with matching segment IDs, weighted by their
reliability. Pixels without same-segment measurements in the local
neighborhood retain their prior depth.}
\label{fig:pipeline}
\end{figure*}

The method has four stages, illustrated in Fig.~\ref{fig:pipeline}.
First, \emph{global sparse-measurement filtering} removes grossly
implausible measurements before any local processing
(Section~\ref{sec:method:prefilter}). Second,
and independently, \emph{semantic region filtering and separation}
converts an off-the-shelf semantic segmentation into distinct segments
(Section~\ref{sec:method:instseg}). Third, each segment is assigned by
its semantic class to one of four geometry-driven groups (vertical
structures, ground surfaces, compact or thin objects, and other
classes), which apply group-specific local outlier rejection and fit a
geometric prior: a planar model for three groups and a constant depth
for compact or thin objects (Section~\ref{sec:method:groups}). The
planar models are fitted in inverse depth under a positivity constraint
that guarantees in-front-of-camera depth over the segment's entire
footprint rather than only at the fitting points
(Section~\ref{sec:method:constrainedfit:core}), yielding a complete,
piecewise-parametric depth map. Fourth, a segmentation-gated local
Gaussian process (GP) recovers finer within-segment detail: each pixel
is corrected only by nearby residuals from its own segment, weighted by
their reliability (Section~\ref{sec:method:gp}).

\subsection{Global Sparse-Measurement Filtering}
\label{sec:method:prefilter}

Sparse range measurements, particularly from automotive radar, include
multipath and ghost returns whose depth is grossly inconsistent with
the true surface at their reported location, and which local,
within-frame checks may not detect. Because the camera is rigidly
mounted in a fixed pose, projected depth follows recurring spatial
patterns across frames; we therefore filter each measurement against precomputed pixel-wise depth statistics. As a coarse first stage, this filter does not require extensive data (Section~\ref{sec:ablation:prefilter}).

For each pixel $(u,v)$, we precompute the mean depth $\mu(u,v)$ and
standard deviation $\sigma(u,v)$ from the training data, excluding the evaluated scenes (Section~\ref{sec:experiments:setup}); pixels without
statistics are not filtered. A sparse point $s_i$,
projected to pixel $(u_i,v_i)$ with measured camera-frame forward
depth $z_i$, is classified as implausible if
\begin{equation}
\bigl| z_i - \mu(u_i, v_i) \bigr|
> \kappa \, \sigma(u_i, v_i),
\label{eq:globalprefilter}
\end{equation}
and is removed before subsequent processing. The factor $\kappa$
trades the rejection of gross outliers against the loss of valid
measurements in atypical scenes; we use $\kappa=2$. Finer,
scene-dependent inconsistencies are left to the local checks of
Section~\ref{sec:method:localoutliers}.

\begin{figure*}[!t]
\centering
\begin{minipage}[t]{0.24\textwidth}\centering\includegraphics[width=\linewidth]{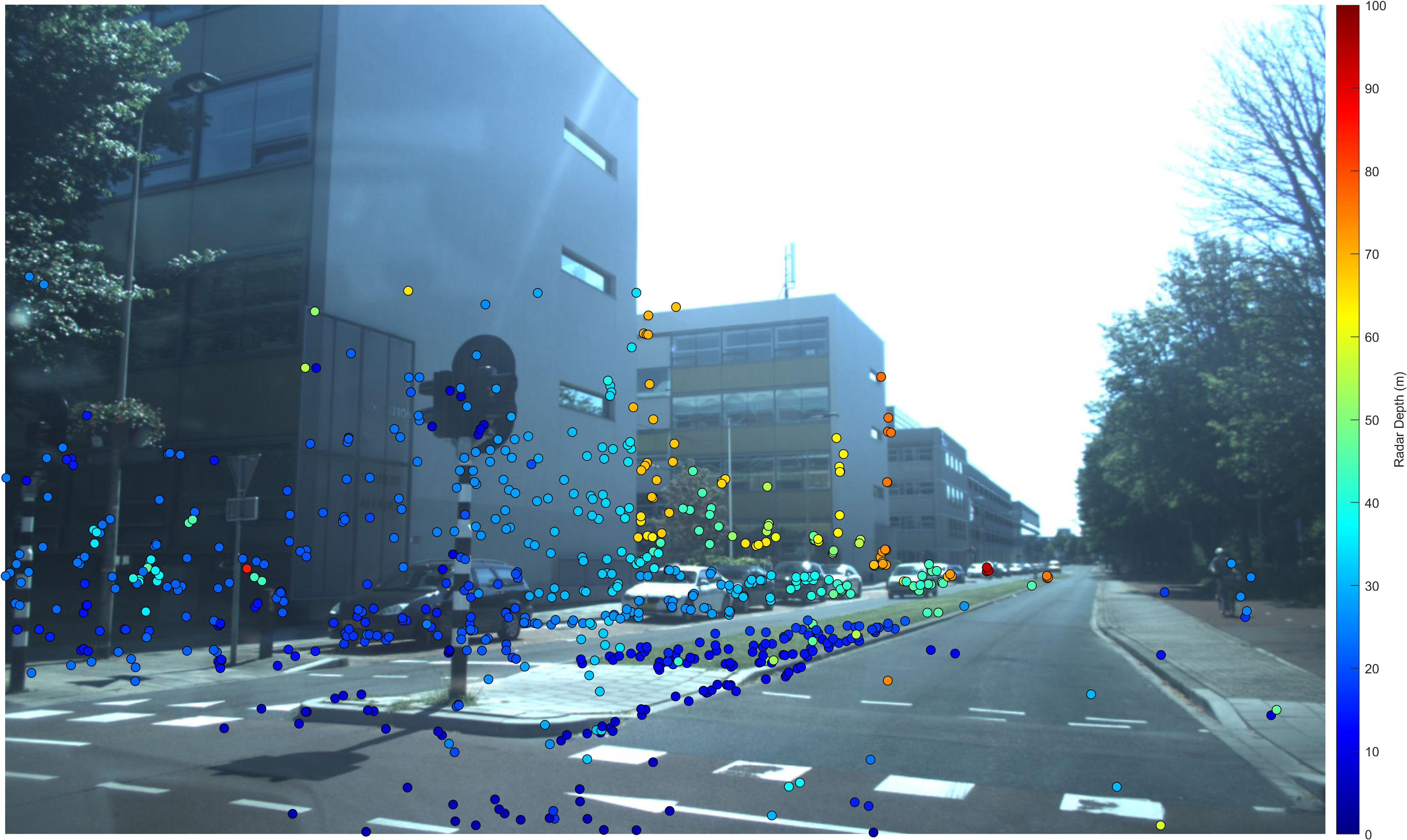}\\[-1mm]\textnormal{(a)}\end{minipage}\hfill
\begin{minipage}[t]{0.24\textwidth}\centering\includegraphics[width=\linewidth]{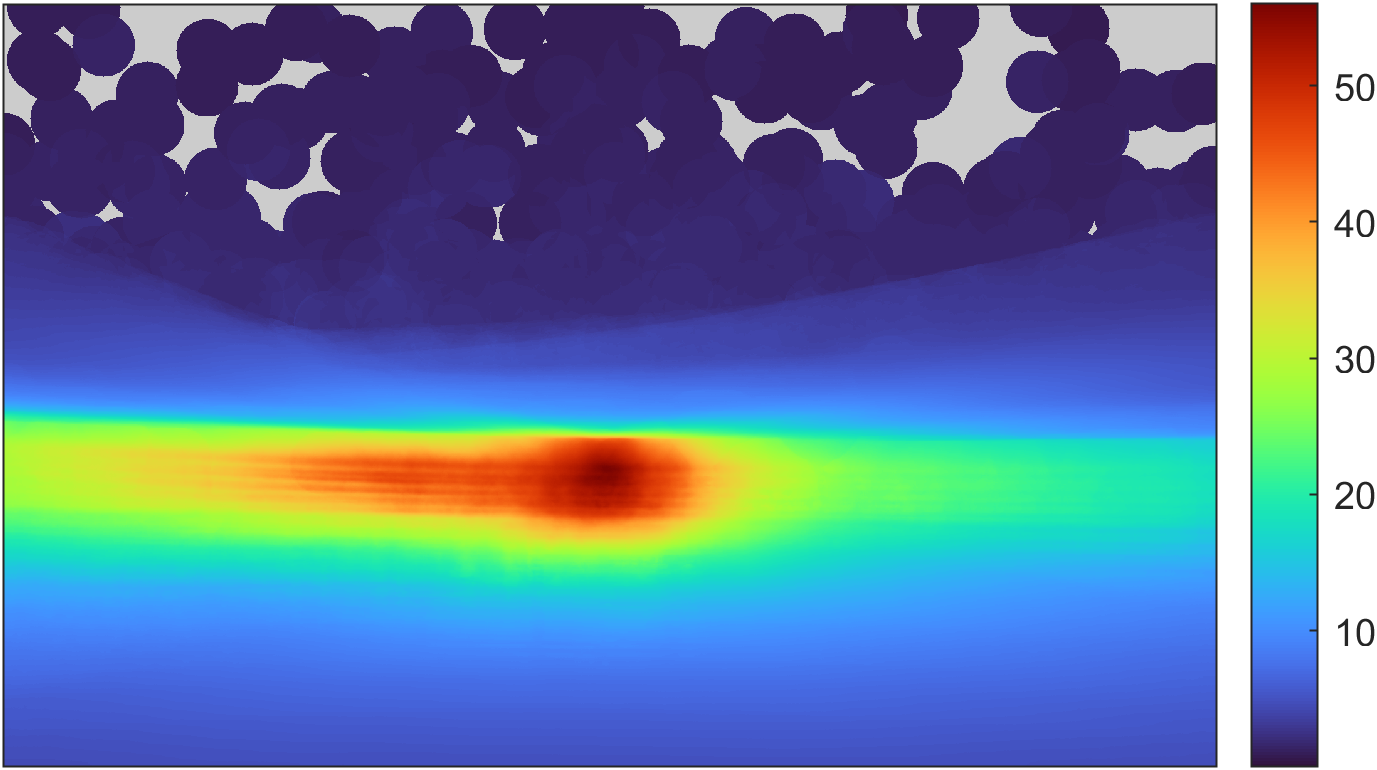}\\[-1mm]\textnormal{(b)}\end{minipage}\hfill
\begin{minipage}[t]{0.24\textwidth}\centering\includegraphics[width=\linewidth]{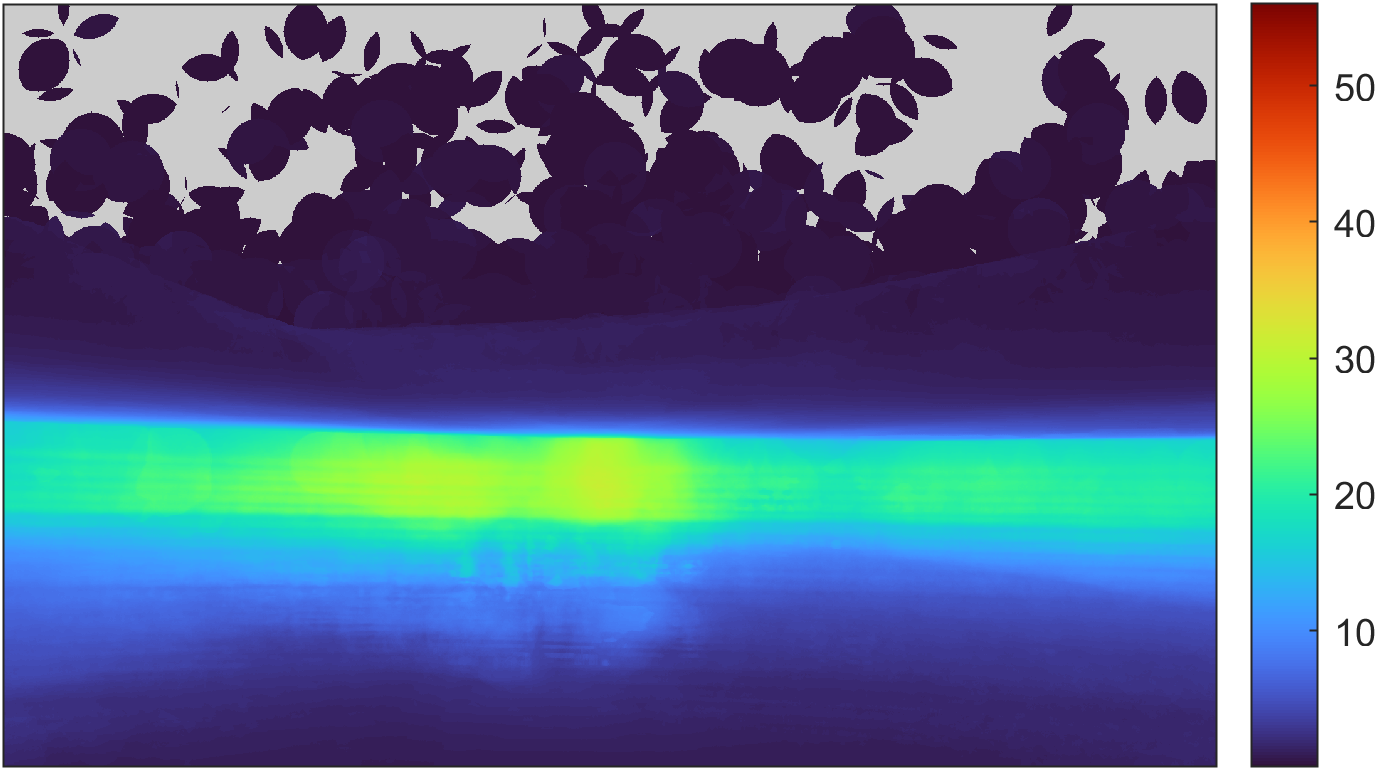}\\[-1mm]\textnormal{(c)}\end{minipage}\hfill
\begin{minipage}[t]{0.24\textwidth}\centering\includegraphics[width=\linewidth]{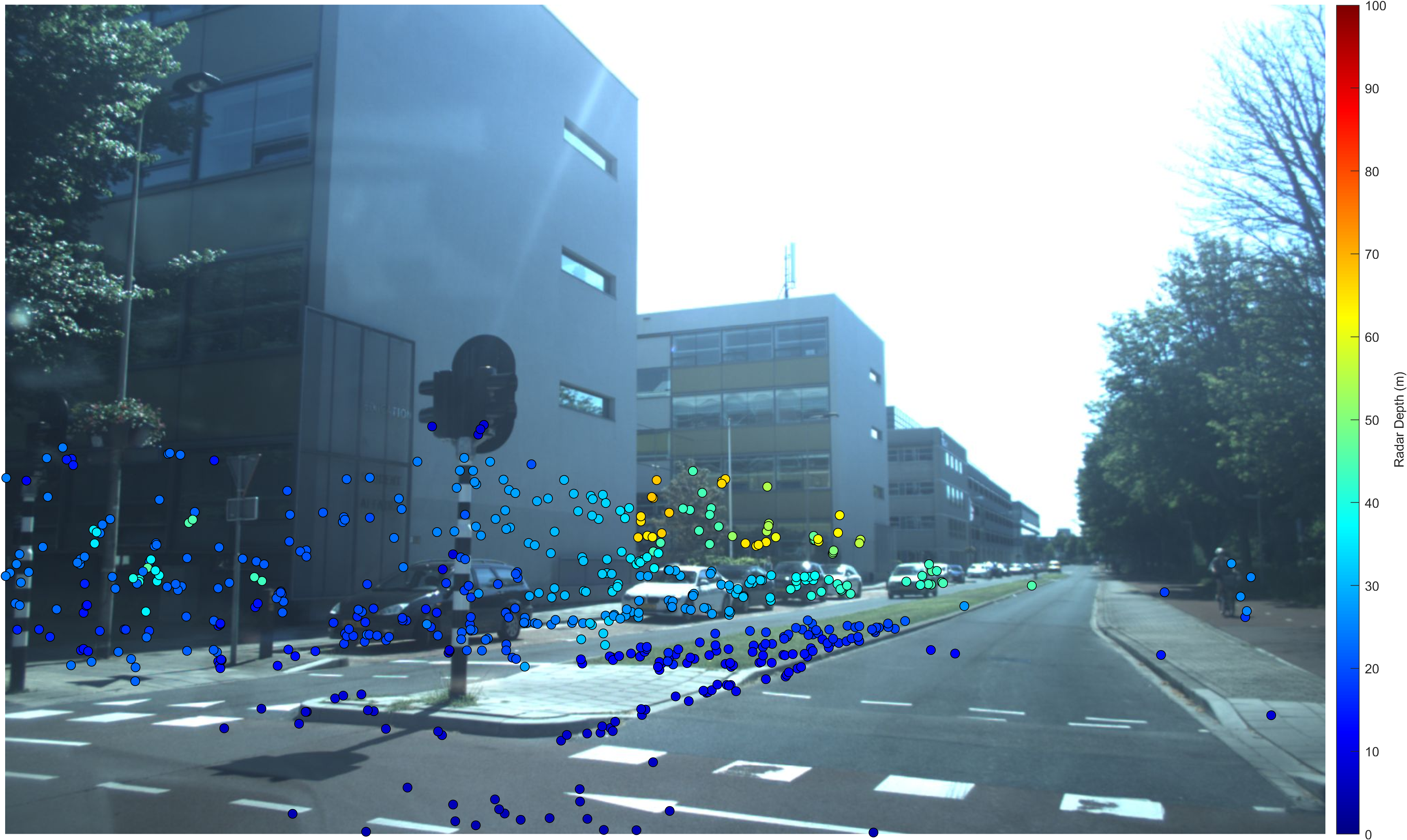}\\[-1mm]\textnormal{(d)}\end{minipage}
\caption{Global sparse-measurement filtering. (a) Original radar
points projected onto the image, colored by measured depth;
(b) precomputed pixel-wise mean depth $\mu(u,v)$ and (c) standard
deviation $\sigma(u,v)$, which define the spatially varying acceptance
interval $\mu(u,v)\pm\kappa\sigma(u,v)$ in \eqref{eq:globalprefilter};
(d) the same frame after filtering, with retained points colored by
depth and rejected points marked by red crosses. Panels (a) and (d)
use the same depth color scale as Fig.~\ref{fig:wholeimage-depth}(a)--(b).}
\label{fig:globalfiltermaps}
\end{figure*}

Fig.~\ref{fig:globalfiltermaps} shows the filter on a representative
frame. Because $\sigma(u,v)$ varies across the image, so does the
permitted deviation $\kappa\sigma(u,v)$: it is tight near the bottom of
the image, where nearby surfaces vary little across scenes, and wider
near the middle of the image, where depth varies strongly.

\subsection{Semantic Region Filtering and Separation}
\label{sec:method:instseg}

\providecolor{GroupV}{RGB}{31,119,180}
\providecolor{GroupG}{RGB}{140,86,75}
\providecolor{GroupC}{RGB}{214,39,40}
\providecolor{GroupO}{RGB}{44,160,44}
\providecommand{\gV}{\textcolor{GroupV}{$\blacksquare$}}
\providecommand{\gG}{\textcolor{GroupG}{$\blacktriangle$}}
\providecommand{\gC}{\textcolor{GroupC}{\raisebox{-0.15ex}{\scalebox{1.7}{$\bullet$}}}}
\providecommand{\gO}{\textcolor{GroupO}{$\blacklozenge$}}

\begin{figure*}[!t]
\centering
\begin{minipage}[t]{0.24\textwidth}\centering\includegraphics[width=\linewidth]{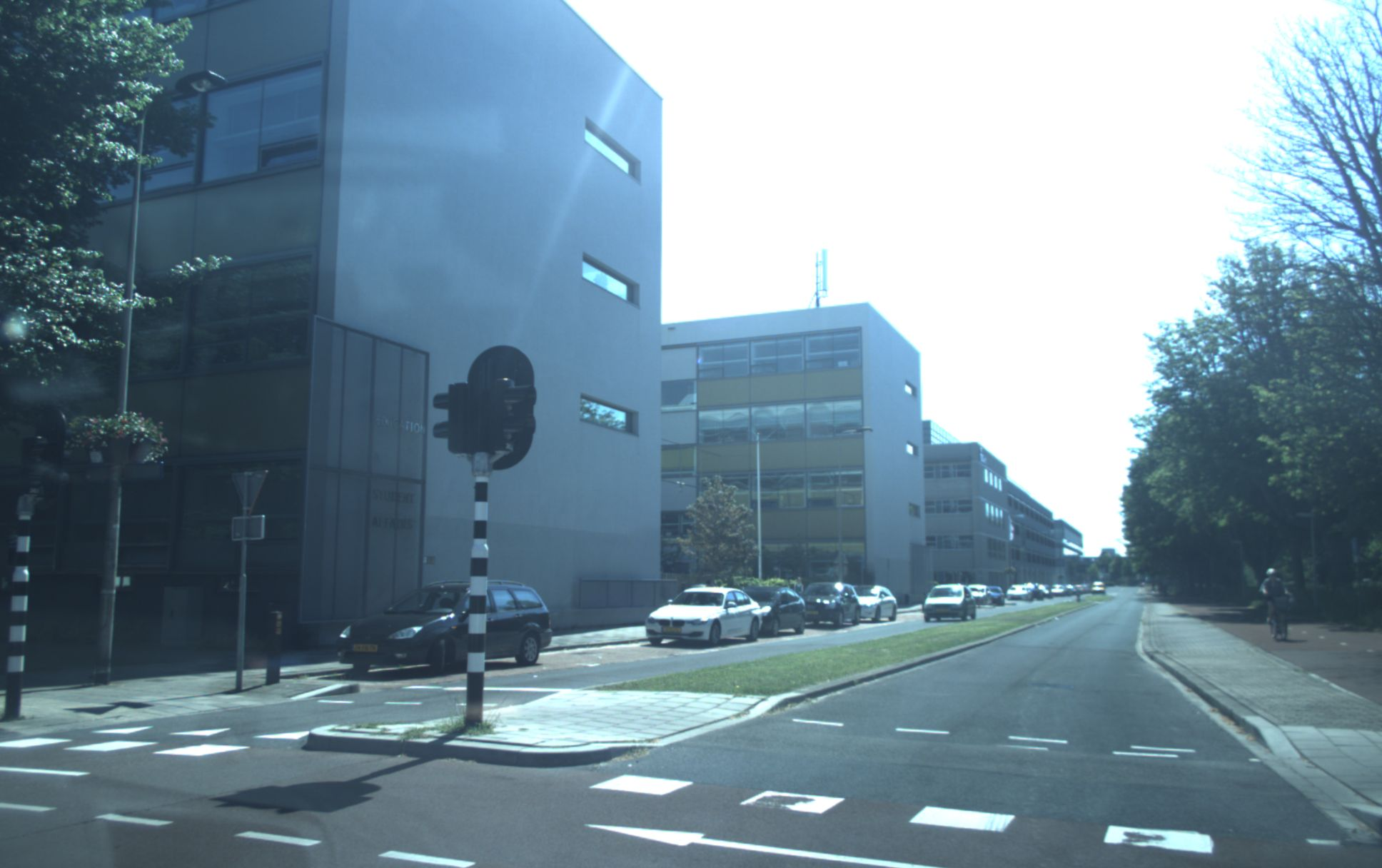}\\[-1mm]\textnormal{(a)}\end{minipage}\hfill
\begin{minipage}[t]{0.24\textwidth}\centering\includegraphics[width=\linewidth]{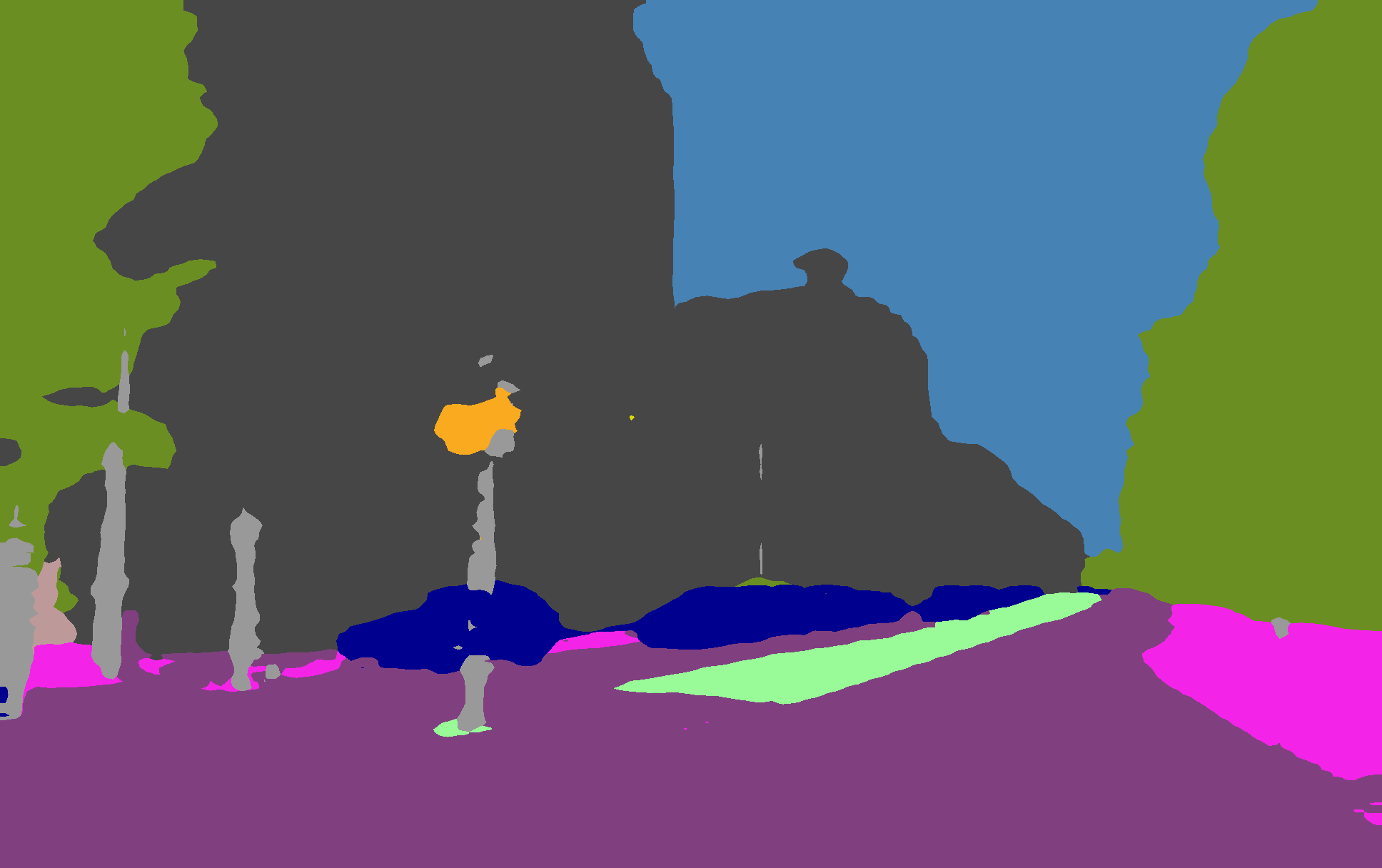}\\[-1mm]\textnormal{(b)}\end{minipage}\hfill
\begin{minipage}[t]{0.24\textwidth}\centering\includegraphics[width=\linewidth]{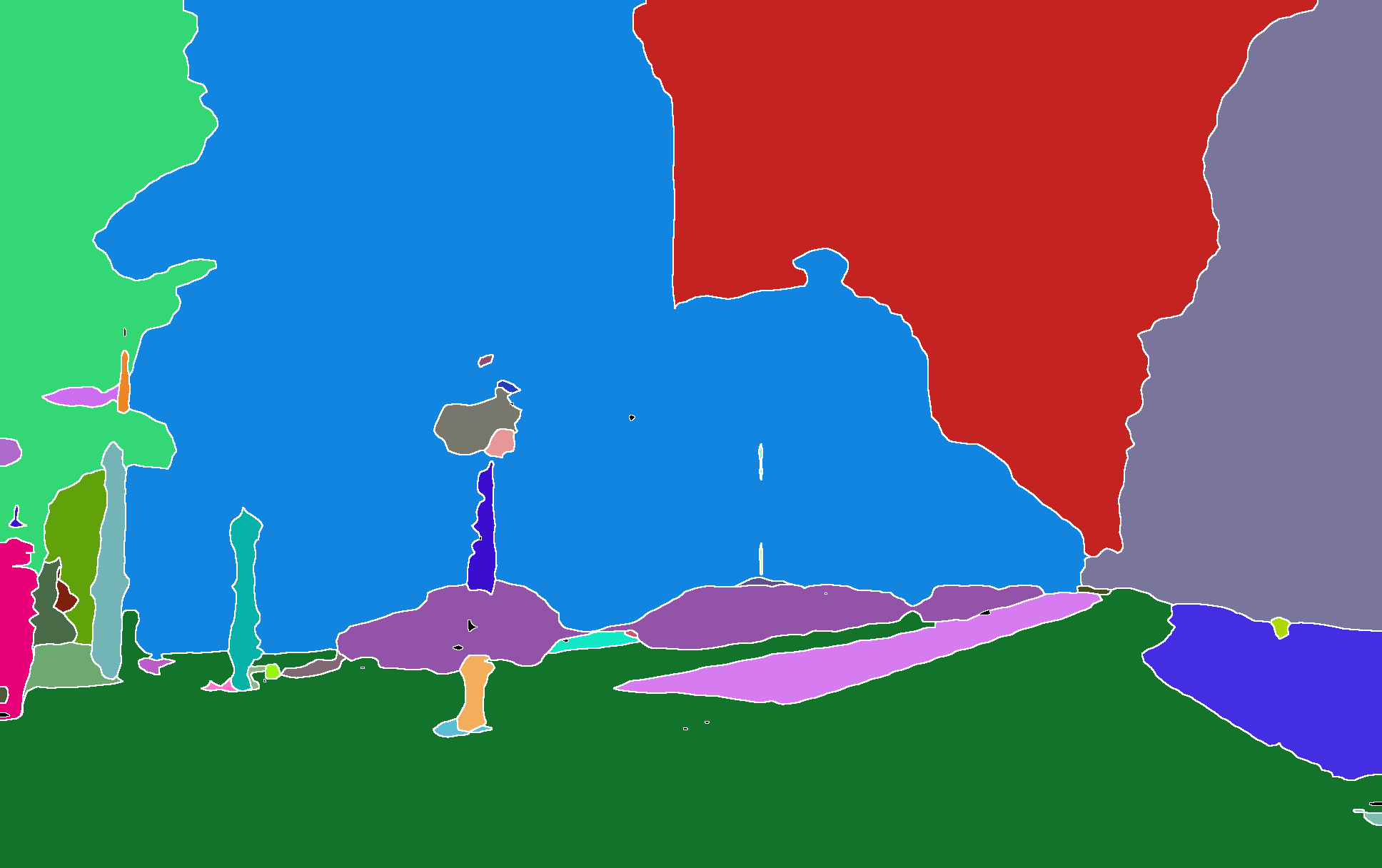}\\[-1mm]\textnormal{(c)}\end{minipage}\hfill
\begin{minipage}[t]{0.24\textwidth}\centering\includegraphics[width=\linewidth]{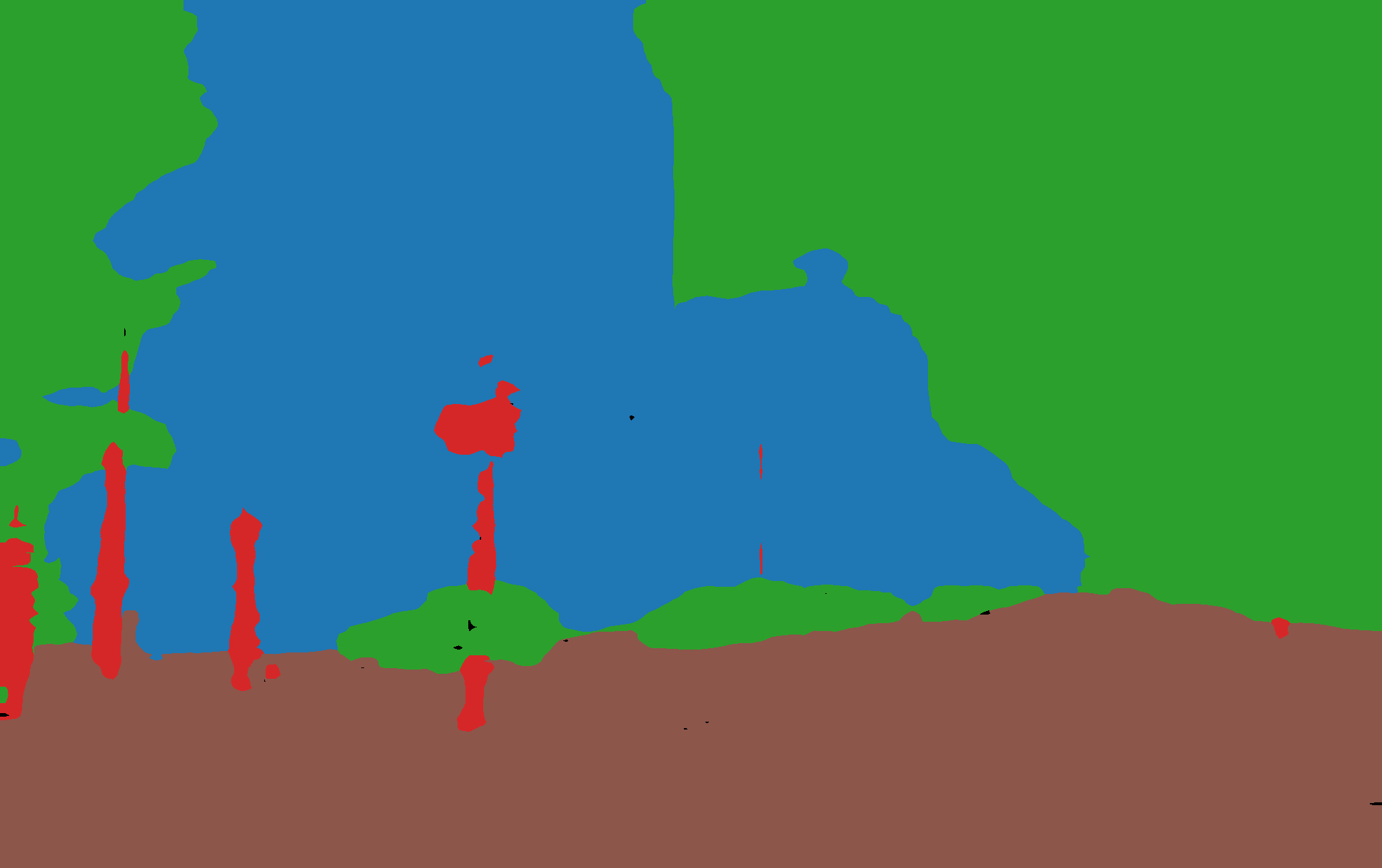}\\[-1mm]\textnormal{(d)}\end{minipage}
\caption{Semantic region filtering and separation. (a) Input image;
(b) SegFormer class map $C(u,v)$; (c) segment-ID map $S(u,v)$, with
each retained segment shown in a distinct color and discarded pixels
($S(u,v)=0$) in black; and (d) processing groups: vertical structures,
ground surfaces, compact or thin objects, and other classes.}
\label{fig:segmentation}
\end{figure*}

We obtain a per-pixel class map $C(u,v)$ from an off-the-shelf
SegFormer model~\cite{xie2021segformer} trained on the 19 Cityscapes
classes (Table~\ref{tab:segformer-classes}). Because one class region
may contain several objects, we separate each class mask into
segments. Connected components smaller than 100 pixels are discarded.
A component is split when its distance transform reveals two or more
interior cores, i.e., regions more than 80 pixels from the component
boundary and larger than 100 pixels; each pixel of the component is
then assigned to its nearest core. This yields a segment-ID map
$S(u,v)$, which all subsequent per-segment operations use; pixels with
$S(u,v)=0$ receive only a flat, constant-depth prior. Each class, and
therefore each segment, belongs to one of four geometry-driven
processing groups (Table~\ref{tab:segformer-classes}), which determine
its subsequent processing (Section~\ref{sec:method:groups}).
Fig.~\ref{fig:segmentation} shows the class map, the resulting
segments, and their processing groups for a representative frame.

\begin{table}[t]
\caption{Semantic classes, zero-based class IDs in the 19-class
SegFormer output, and processing groups: \gV~vertical structures,
\gG~ground surfaces, \gC~compact or thin objects, and \gO~other
classes.}
\label{tab:segformer-classes}
\centering
\small
\setlength{\tabcolsep}{3pt}
\renewcommand{\arraystretch}{1.05}
\begin{tabular}{c l c @{\hspace{8pt}} c l c}
\hline
ID & Semantic class & Group & ID & Semantic class & Group \\
\hline
0 & road          & \gG & 10 & sky        & \gO \\
1 & sidewalk      & \gG & 11 & person     & \gC \\
2 & building      & \gV & 12 & rider      & \gC \\
3 & wall          & \gV & 13 & car        & \gO \\
4 & fence         & \gO & 14 & truck      & \gO \\
5 & pole          & \gC & 15 & bus        & \gO \\
6 & traffic light & \gC & 16 & train      & \gO \\
7 & traffic sign  & \gC & 17 & motorcycle & \gC \\
8 & vegetation    & \gO & 18 & bicycle    & \gC \\
9 & terrain       & \gG &    &            &     \\
\hline
\end{tabular}
\end{table}

\subsection{Group-Specific Filtering and Geometric Modeling}
\label{sec:method:groups}
\label{sec:method:localoutliers}
\label{sec:method:localoutliers:nonground}
\label{sec:method:constrainedfit}
\label{sec:method:constrainedfit:ransac}

After global sparse-measurement filtering and semantic region filtering
and separation, each segment is
processed according to its geometric group. Before applying the
group-specific procedure, we retain the largest connected component of
the segment mask and erode its boundary by $3$ pixels. This erosion
reduces the influence of points near uncertain SegFormer boundaries,
where small segmentation errors may assign pixels to the wrong region.
It also accounts for the radar's substantially coarser angular
resolution relative to the image grid, which can cause a projected
return near a boundary to originate from a neighboring surface. If
fewer than six sparse measurements remain after mask preprocessing, there is
insufficient evidence for reliable geometric fitting; in this case, we
retain a group-specific constant-depth prior for the segment
($10$ m for ground surfaces and $25$ m otherwise).

Planar groups use the model of
Section~\ref{sec:method:constrainedfit:core}, with $b=0$ for upright
structures and all coefficients free for ground surfaces.
The following category-specific procedures use DBSCAN for spatial
clustering and RANSAC for robust geometric selection where appropriate.
Table~\ref{tab:group-processing} summarizes their filtering checks and
geometric priors; implementation settings are given in
Section~\ref{sec:method:implementation}.

\begin{table*}[t]
\caption{Summary of group-specific filtering checks and geometric priors.}
\label{tab:group-processing}
\centering
\footnotesize
\setlength{\tabcolsep}{3pt}
\renewcommand{\arraystretch}{1.35}
\begingroup
\arrayrulecolor{TableGrid}
\setlength{\arrayrulewidth}{0.4pt}
\begin{tabular}{|p{0.155\textwidth}|>{\centering\arraybackslash}p{0.085\textwidth}|>{\centering\arraybackslash}p{0.085\textwidth}|>{\centering\arraybackslash}p{0.14\textwidth}|>{\centering\arraybackslash}p{0.24\textwidth}|>{\centering\arraybackslash}p{0.22\textwidth}|}
\hline
\rowcolor{TableNavy}
\textcolor{white}{\textbf{Group}} & \textcolor{white}{\textbf{Depth check}} & \textcolor{white}{\textbf{kNN check}} & \textcolor{white}{\textbf{DBSCAN}} & \textcolor{white}{\textbf{RANSAC}} & \textcolor{white}{\textbf{Geometric prior}} \\
\hline
\textbf{Vertical structures} & \textcolor{TableTeal}{$\checkmark$} & \textcolor{TableCoral}{$\times$} & \textcolor{TableTeal}{$\checkmark$} & 2-point line + VP cue & Upright plane, $b=0$ \\
\hline
\textbf{Ground surfaces} & \textcolor{TableTeal}{$\checkmark$} & \textcolor{TableTeal}{$\checkmark$} & \textcolor{TableCoral}{$\times$} & 3-point 3D plane & General plane, $a,b,c$ \\
\hline
\textbf{Compact / thin objects} & \textcolor{TableCoral}{$\times$} & \textcolor{TableCoral}{$\times$} & \textcolor{TableTeal}{\textbf{$\checkmark$ closest cluster}} & \textcolor{TableCoral}{$\times$} & Constant depth \\
\hline
\textbf{Other classes} & \textcolor{TableCoral}{$\times$} & \textcolor{TableCoral}{$\times$} & \textcolor{TableTeal}{$\checkmark$} & 2-point line, top support & Upright plane, $b=0$ \\
\hline
\end{tabular}
\arrayrulecolor{black}
\endgroup
\end{table*}

\subsubsection{Vertical Structures}
\label{sec:method:constrainedfit:wallfit}
Vertical structures comprise building and wall segments (classes
$\{2,3\}$). For each measurement $i$, we compute a depth-consistency
score from its five nearest image-space neighbors,
$q_i^{\mathrm{depth}}=\lvert z_i-\operatorname{median}_{j\in\mathcal{N}_5(i)}z_j\rvert$.
We reject measurements whose score exceeds the median by three scaled
median absolute deviations:
\begin{equation}
q_i^{\mathrm{depth}} > \operatorname{median}(\mathbf{q}^{\mathrm{depth}})
      + 3(1.4826)\operatorname{MAD}(\mathbf{q}^{\mathrm{depth}}),
\label{eq:hampel}
\end{equation}
where $\mathcal{N}_5(i)$ indexes the five nearest image-space
neighbors, $\mathbf{q}^{\mathrm{depth}}$ contains the segment's scores,
and $\operatorname{MAD}(\mathbf{q})=\operatorname{median}_i
\lvert q_i-\operatorname{median}(\mathbf{q})\rvert$. The survivors
are clustered by DBSCAN in the top-down $X$--$Z$ plane, excluding noise.

Because building and wall segments are approximately upright, we perform
robust geometric selection in the $X$--$Z$ plane, where an upright plane
appears as a line. Sequential two-point RANSAC extracts candidate lines;
when available, the image-derived vanishing direction guides selection.
A selected line is rejected only when both its angular mismatch exceeds
$30^\circ$ and the coefficient of variation of along-line inlier-bin
counts exceeds 1. Its inliers, rather than the line itself, determine
the observations for the final positivity-constrained inverse-depth fit
with $b=0$.

\begin{figure*}[!t]
\centering
\includegraphics[width=7.11in]{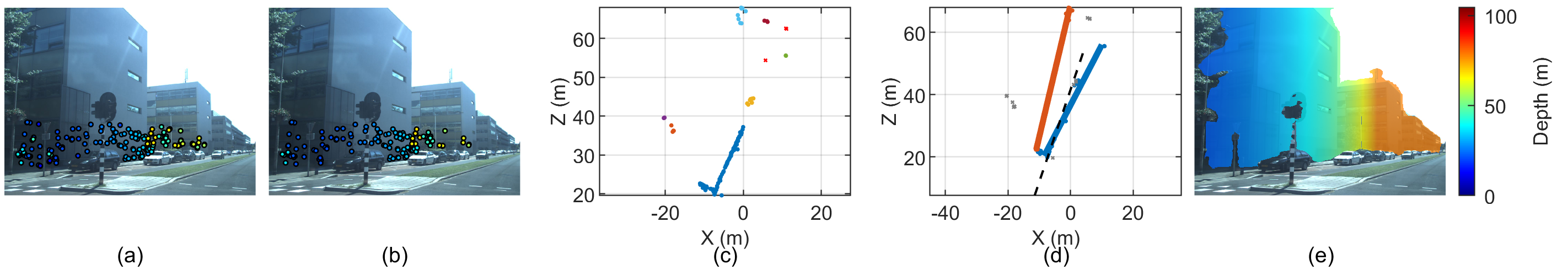}
\caption{Filtering and geometric modeling for a representative
vertical-structure segment. Points are colored by measured depth and
removed points are marked by red crosses. (a) 312 measurements after
global filtering and mask preprocessing; (b) 255 after the pixel-space
depth-consistency check; (c) 241 after top-down DBSCAN in the
$X$--$Z$ plane; (d) sequential two-point RANSAC line hypotheses and
the image-derived vanishing-point orientation (black dashed line); and
(e) dense depth from the final positivity-constrained upright plane.}
\label{fig:vertical-processing}
\end{figure*}

Fig.~\ref{fig:vertical-processing} shows the filtering and modeling
stages for a representative building segment.

\subsubsection{Ground Surfaces}
\label{sec:method:localoutliers:ground}
Ground surfaces include road, sidewalk, and terrain (classes
$\{0,1,9\}$). We first apply the depth-consistency test in
\eqref{eq:hampel}. Let $\mathcal{I}_s$ be the surviving measurements
and $N_s=|\mathcal{I}_s|$. If $N_s\ge2$, we project them into the
$X$--$Z$ plane and compute each point's mean distance to its
$K_s=\min(3,N_s-1)$ nearest neighbors,
\[
q_i^{\mathrm{space}}=K_s^{-1}\sum_{j\in\mathcal{N}_{K_s}^{XZ}(i)}
\sqrt{(X_i-X_j)^2+(Z_i-Z_j)^2}.
\]
We apply the same median/MAD rule to these spatial-isolation scores;
the second check is skipped when fewer than two points survive the first.

\begin{figure*}[!t]
\centering
\includegraphics[width=7.11in]{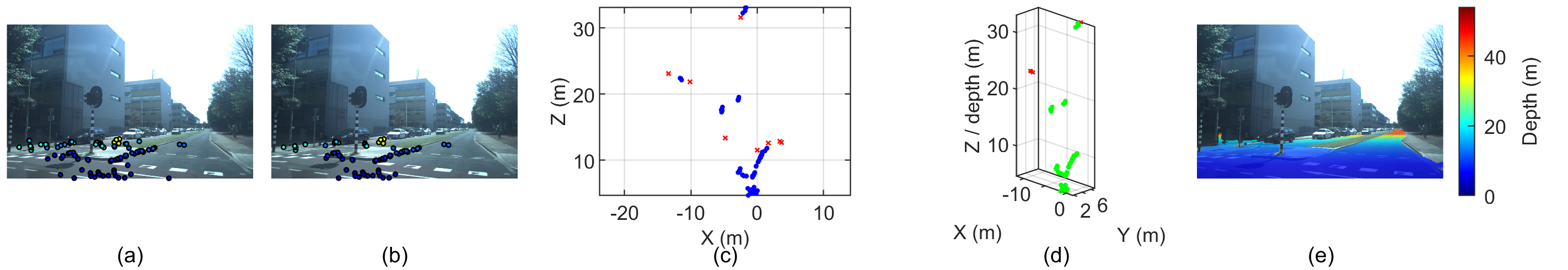}
\caption{Filtering and geometric modeling for a representative
ground-surface segment. Points are colored by measured depth and
removed points are marked by red crosses. (a) 177 measurements after
global filtering and mask preprocessing; (b) 130 after the
depth-consistency check; (c) 116 after the top-down $k$NN check in the
$X$--$Z$ plane; (d) three-point 3D RANSAC with 73 selected inliers;
and (e) dense depth from the fitted plane.}
\label{fig:ground-processing}
\end{figure*}

Three-point RANSAC then selects a plane directly in 3D, allowing ground
slope and camber. The selected inliers feed the positivity-constrained
inverse-depth fit with all coefficients $(a,b,c)$ free. If no plane
meets the support requirement, we use the ground constant-depth prior.
Fig.~\ref{fig:ground-processing} shows a representative ground-surface
segment through filtering, plane selection, and depth reconstruction.

\subsubsection{Compact or Thin Objects}
\label{sec:method:constrainedfit:person}
\begin{figure*}[!t]
\centering
\includegraphics[width=4.41in]{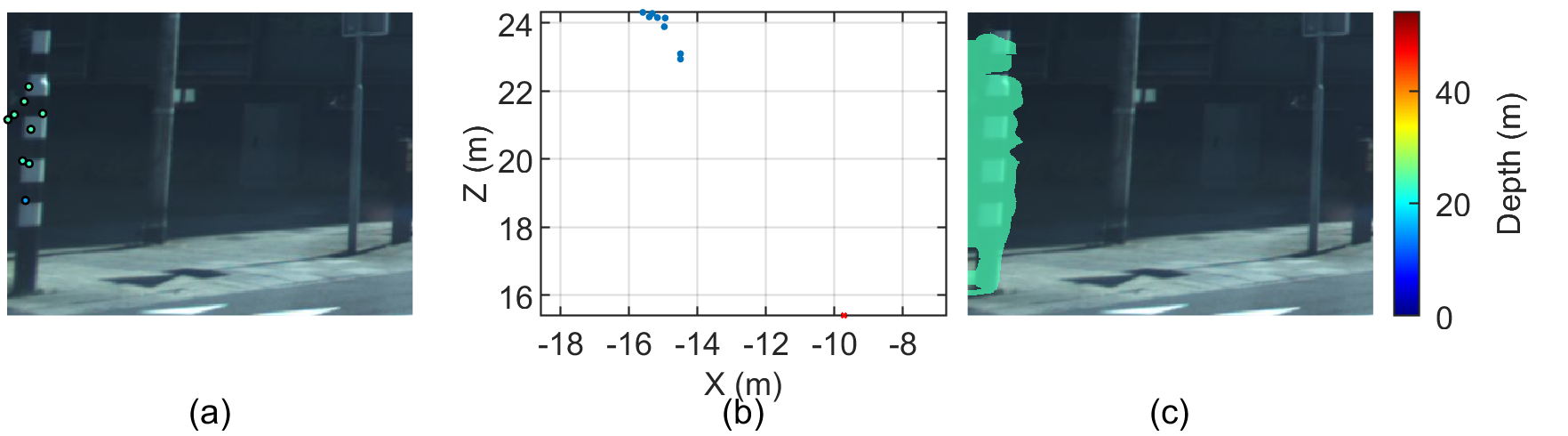}
\caption{Constant-depth estimation for a representative motorcycle
segment. (a) 13 measurements after global filtering and mask
preprocessing, colored by measured depth; (b) top-down DBSCAN in the
$X$--$Z$ plane, giving three clusters and one noise measurement (red
cross), with the closest cluster highlighted; and (c) the
constant-depth prediction from the closest cluster.}
\label{fig:compact-object-processing}
\end{figure*}

Compact or thin objects include poles, traffic lights, traffic signs,
people, riders, motorcycles, and bicycles (classes
$\{5,6,7,11,12,17,18\}$). We cluster their measurements using top-down
DBSCAN and assign the mean depth of the valid cluster with the smallest
mean depth uniformly across the segment. If no valid cluster remains,
we use the mean depth of the segment's original measurements. This
constant-depth prior avoids unstable plane fits on small or narrow
regions.
Fig.~\ref{fig:compact-object-processing} illustrates the DBSCAN-based
constant-depth estimate for a representative motorcycle segment.

\subsubsection{Other Semantic Classes}
\label{sec:method:groups:other}
\begin{figure*}[!t]
\centering
\includegraphics[width=5.91in]{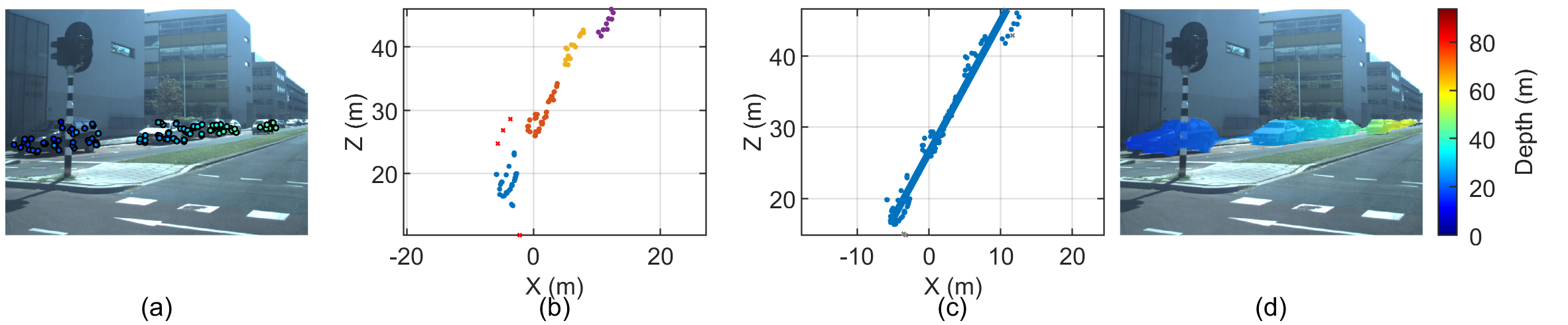}
\caption{Filtering and geometric modeling for a representative
other-semantic-class segment. Points are colored by measured depth and
removed points are marked by red crosses. (a) 55 measurements after
global filtering and mask preprocessing; (b) 45 after top-down DBSCAN
in the $X$--$Z$ plane removes 10 isolated points; (c) a two-point
RANSAC line supported by 42 points; and (d) dense depth from the
fitted upright plane.}
\label{fig:other-processing}
\end{figure*}

The remaining semantic classes are clustered by top-down DBSCAN.
Sequential two-point RANSAC selects a supported line with the strongest measurement consensus; unlike the vertical-structure group, this group does
not use the image-derived vanishing-direction cue. The selected line
provides inliers for a positivity-constrained upright-plane fit with
$b=0$, rather than defining the plane directly. If no line meets the
support requirement, we use the constant-depth fallback prior.
Fig.~\ref{fig:other-processing} shows a representative segment from
the remaining semantic classes through clustering and plane fitting.

\subsubsection{Implementation Details}
\label{sec:method:implementation}
For reproducibility, DBSCAN is applied to vertical structures, compact
or thin objects, and other semantic classes in the top-down $X$--$Z$
plane, with $\varepsilon=2\,\mathrm{m}$ and $\mathrm{minPts}=3$. If
fewer than three points remain, DBSCAN is skipped and all remaining
points are retained. Sequential two-point RANSAC is used for vertical
structures and other semantic classes, extracting up to three lines
with 2000 trials per line, a $2\,\mathrm{m}$ inlier threshold, and
minimum support $\max(10,\operatorname{round}(0.03N))$. When available,
the vanishing-point cue guides vertical line selection; a selected line
is rejected only if its angular mismatch exceeds $30^\circ$ and the
coefficient of variation of along-line inlier-bin counts exceeds 1.
Three-point RANSAC is used for ground surfaces, with 2000 trials, a
$0.3\,\mathrm{m}$ perpendicular-distance threshold, and minimum
support $\max(10,\operatorname{round}(0.2N))$. The random seed is reset
to 0 for each segment before RANSAC. Here, $N$ denotes the number of
measurements remaining after group-specific filtering and immediately
before RANSAC. Finally, predicted plane depths are clamped to
$[0,\, z_{\max} + 10\,\mathrm{m}]$, where $z_{\max}$ is the largest
inlier depth of the segment, which bounds the depth where the plane is
nearly parallel to the camera ray.

\subsection{Positivity-Constrained Planar Depth Model}
\label{sec:method:camera}
\label{sec:method:constrainedfit:core}

Three of the four processing groups model a segment's depth with a
plane. Let $(u,v)$ denote pixel coordinates and
$K_{\mathrm{cam}} = \bigl(\begin{smallmatrix}
f_x & 0 & c_x \\ 0 & f_y & c_y \\ 0 & 0 & 1 \end{smallmatrix}\bigr)$
the camera-intrinsic matrix. We work in normalized image coordinates
$x_n = (u-c_x)/f_x$ and $y_n = (v-c_y)/f_y$, under which a
camera-frame point $(X,Y,Z)$, with $X$ lateral, $Y$ along the camera's
vertical axis and $Z$ the forward depth, projects as $x_n = X/Z$,
$y_n = Y/Z$. A plane $\mathbf{n}^\top\mathbf{p} + d = 0$, with
$\mathbf{p}=(X,Y,Z)^\top$ and nonzero normal
$\mathbf{n}=(n_1,n_2,n_3)^\top$, intersects the camera ray
$\mathbf{p} = Z\,[x_n, y_n, 1]^\top$ at depth
\begin{equation}
Z(x_n,y_n) \;=\; \frac{-d}{n_1 x_n + n_2 y_n + n_3}.
\label{eq:rayplane}
\end{equation}
A plane fitted to a segment's sparse measurements by unconstrained
least squares or PCA can fit those measurements well and still have a
vanishing or negative denominator in \eqref{eq:rayplane} elsewhere in
the segment's footprint, because the measurements are a small,
spatially biased sample of it. Such pixels receive infinite or
negative, i.e., behind-the-camera, depth.

We avoid this by fitting in inverse depth. For a plane not passing
through the camera center ($d\ne0$), substituting
$\rho \triangleq 1/Z$ into \eqref{eq:rayplane} gives
\begin{equation}
\begin{gathered}
\rho(x_n,y_n) \;=\; a\,x_n + b\,y_n + c,
\\
a = -\tfrac{n_1}{d},\quad b = -\tfrac{n_2}{d},\quad c = -\tfrac{n_3}{d},
\end{gathered}
\label{eq:invdepth}
\end{equation}
which is affine in the normalized image coordinates. The coefficients
$a$ and $b$ describe inverse-depth variation along the horizontal and
vertical image directions, and $c$ is the intercept. Setting $b=0$
restricts the model to an upright plane, parallel to the camera's $Y$
axis; leaving all three free permits a general orientation. Because
$Z>0$ if and only if $\rho>0$, and $\rho$ is linear in $(a,b,c)$,
positive depth over the footprint becomes a set of linear constraints
on the coefficients.

\smallskip
\noindent\textbf{Sufficiency of the bounding-box corners.} Let
$\mathcal{F}$ denote the segment's footprint in normalized image
coordinates and $\mathcal{B}\supseteq\mathcal{F}$ its axis-aligned
bounding box, with corners $(x_n^{(k)}, y_n^{(k)})$, $k=1,\dots,4$.
An affine function attains its minimum over a box at one of the box's
corners, so
\begin{equation}
\begin{aligned}
\min_{(x_n,y_n) \in \mathcal{F}} \rho(x_n,y_n)
&\;\ge\; \min_{(x_n,y_n) \in \mathcal{B}} \rho(x_n,y_n)\\
&\;=\; \min_{k \in \{1,\dots,4\}} \rho\bigl(x_n^{(k)}, y_n^{(k)}\bigr).
\end{aligned}
\label{eq:corners}
\end{equation}
Enforcing $\rho \ge \rho_{\min}$ at the four corners is therefore
sufficient, and only slightly conservative, for
$\rho \ge \rho_{\min}$ at every pixel of the segment.

\smallskip
\noindent\textbf{Constrained least squares.} Given the $N_{\mathrm{fit}}$
measurements selected for a segment
(Section~\ref{sec:method:groups}), we fit $(a,b,c)$ by
\begin{equation}
\begin{aligned}
\min_{a,b,c} \quad & \sum_{i=1}^{N_{\mathrm{fit}}} \bigl( a\,x_n^{(i)} + b\,y_n^{(i)} + c - \rho_i \bigr)^2 \\
\text{s.t.} \quad & a\,x_n^{(k)} + b\,y_n^{(k)} + c \;\ge\; \rho_{\min}, \quad k = 1,\dots,4,
\end{aligned}
\label{eq:conqp}
\end{equation}
where $\rho_i=1/z_i$ is the measured inverse depth of measurement $i$
and $\rho_{\min} = 10^{-3}\,\mathrm{m}^{-1}$ keeps the predicted depth
finite rather than merely positive. Problem \eqref{eq:conqp} is a
small convex quadratic program, with three variables and four
constraints for ground surfaces and two variables ($b=0$) for upright
planes, and is solved exactly.

We denote the resulting per-pixel geometric prior by
$\hat{Z}_{\mathrm{prior}}(u,v)$, whether obtained from a fitted plane,
a representative segment depth, or a constant-depth fallback.

\subsection{Segmentation-Gated Local Gaussian Process Residual Correction}
\label{sec:method:gp}

The piecewise-parametric prior of Section
\ref{sec:method:constrainedfit} captures the dominant geometric trend
within each segment but cannot represent finer within-segment
depth variation. Local Gaussian processes (GPs) are well suited to
capturing such local detail: they regress sparse, irregular, and noisy
measurements without training, weighting each measurement by its
reliability~\cite{gau2026active,javadi2026single}. We therefore model
the \emph{residual} between measured sparse depth and the Section
\ref{sec:method:constrainedfit} prediction with a local GP, evaluated in
the sensor's angular domain and gated by the segment IDs defined in
Section~\ref{sec:method:instseg}.

\subsubsection{Residual Formulation in the Angular Domain}
\label{sec:method:gp:residual}
For each sparse measurement $i$ that survived outlier rejection,
let $\hat{Z}_{\mathrm{prior},i}=\hat{Z}_{\mathrm{prior}}(u_i,v_i)$
denote its prior prediction, evaluated from its own segment's model,
and $z_i$ its measured depth; its residual is
$r_i = z_i - \hat{Z}_{\mathrm{prior},i}$. We represent each point's location not by
image pixel coordinates but by its azimuth and elevation angle
$(\theta_i, \phi_i)$ relative to the camera, which better reflects the
sensor's native (and, for radar, genuinely angular) resolution and
avoids the coordinate distortion introduced by perspective projection
at wide fields of view.
Angles are measured in degrees. For a camera-frame point $(X,Y,Z)$,
we use $\theta=\operatorname{atan2}(X,Z)$ and
$\phi=\operatorname{atan2}(Y,\sqrt{X^2+Z^2})$, with both results
converted to degrees. A target pixel $(u^*,v^*)$ has angles
$(\theta^*,\phi^*)$ obtained from its camera ray. Thus, pixel and
angular coordinates refer to the same prediction location.

\subsubsection{Kernel and Per-Point Noise Model}
\label{sec:method:gp:kernel}
We place a zero-mean GP prior over the residual field, with a
squared-exponential kernel over angular position,
\begin{equation}
k\bigl((\theta,\phi), (\theta',\phi')\bigr) \;=\; \sigma_f^2 \exp\!\left( -\frac{(\theta-\theta')^2 + (\phi - \phi')^2}{2\ell^2} \right),
\label{eq:kernel}
\end{equation}
with amplitude $\sigma_f = 25\,\mathrm{m}$ and angular length scale
$\ell$ in degrees. Each measurement additionally
carries a heteroscedastic observation noise variance
$\sigma_i^2$ reflecting its reliability; $\sigma_i$ is distinct from
the pixel-wise global-filter statistic $\sigma(u,v)$ in
Section~\ref{sec:method:prefilter}. For vertical structures and
other semantic classes, measurements within the inlier distance
threshold of the final top-down line receive
$\sigma_i=\sqrt{3}\,\mathrm{m}$ (Sections
\ref{sec:method:constrainedfit:wallfit} and
\ref{sec:method:groups:other}). Measurements that survive filtering but
lie outside this threshold are retained as \emph{noisy inliers} with
$\sigma_i=5\sqrt{3}\,\mathrm{m}$. For compact or thin objects, the
selected depth cluster supplies the trusted measurements; surviving
measurements in other clusters receive the higher noise level
(Section~\ref{sec:method:constrainedfit:person}). Ground-surface
measurements passing both local checks receive the lower noise level
without a further inlier/noisy-inlier distinction
(Section~\ref{sec:method:localoutliers:ground}). The noise levels
$\sigma_i=\sqrt{3}\,\mathrm{m}$ and $5\sqrt{3}\,\mathrm{m}$ and the
amplitude $\sigma_f=25\,\mathrm{m}$ are design parameters fixed across
all scenes and both sensors; the larger noise level lets noisy inliers
contribute to the correction with substantially less weight.

\subsubsection{Segmentation Gating}
\label{sec:method:gp:gate}
For a target pixel with angular position $(\theta^*, \phi^*)$
and segment ID $S^*=S(u^*,v^*)$, let $S_i=S(u_i,v_i)$ denote the
segment ID of measurement $i$. The candidate pool is
first restricted to points within a fixed angular locality radius,
$\{ i : \lVert (\theta_i,\phi_i) - (\theta^*,\phi^*) \rVert \le r_{\mathrm{loc}} \}$,
and then --- a key design choice of this work --- \emph{hard-gated}
to retain only points satisfying $S_i=S^*$. This gate admits
no fallback: if no same-segment measurement lies within
$r_{\mathrm{loc}}$, the target pixel's correction is defined to be
zero, and its final prediction is simply its Section
\ref{sec:method:constrainedfit} prior unchanged. We motivate this
design by the observation that spatial proximity in angular (or pixel)
space is not evidence of surface continuity across an object
boundary; a measurement from an adjacent but distinct object
carries no information about the target pixel's true surface, however
close it happens to fall.

If more than $M_{\max}$ points remain after gating, only the
$M_{\max}$ angularly nearest are retained. This caps the size of each target
pixel's local GP covariance matrix and its factorization cost, keeping
per-pixel computation bounded even when many same-segment measurements
fall within the locality radius. We use $r_{\mathrm{loc}}=2^\circ$ and
$M_{\max}=10$.

\subsubsection{Length-Scale Optimization and Prediction}
\label{sec:method:gp:prediction}
For each target pixel independently, we fit the kernel length scale
$\ell$ in \eqref{eq:kernel} by maximizing the exact Gaussian marginal
likelihood of the local (gated, capped) residuals under a
zero-mean GP with covariance $K_{\mathrm{GP}} + \Sigma$, using a
bounded one-dimensional search over $\ell \in [0.1^\circ, 10^\circ]$.
Here, $K_{\mathrm{GP}}$ is the kernel matrix of the retained local
measurements and $\Sigma=\mathrm{diag}(\sigma_i^2)$ is their
observation-noise covariance. Given the
optimized $\ell$, the predictive mean and variance of the residual at
the target location follow the standard GP regression posterior,
\begin{align}
\hat{r}(\theta^*,\phi^*) &= \mathbf{k}_*^\top \bigl(K_{\mathrm{GP}} + \Sigma\bigr)^{-1} \mathbf{r}, \label{eq:gpmean}\\
v_r(\theta^*,\phi^*) &= k_{**} - \mathbf{k}_*^\top \bigl(K_{\mathrm{GP}} + \Sigma\bigr)^{-1} \mathbf{k}_*, \label{eq:gpvar}
\end{align}
where $\hat{r}$ is the posterior residual mean, $v_r$ is the posterior
variance of the latent residual, $\mathbf{r}$ collects the gated
residuals, $\mathbf{k}_*$ is the vector of kernel
evaluations between the target and each retained measurement, and $k_{**} =
\sigma_f^2$ is the prior (self-)variance. When the gated candidate
pool is empty, we define $\hat{r} = 0$ and report the prior variance
$\sigma_f^2$ to reflect the complete absence of local evidence. The
final depth prediction at every pixel is
\begin{equation}
\hat{Z}_{\mathrm{final}}(u^*,v^*) \;=\; \hat{Z}_{\mathrm{prior}}(u^*,v^*) \;+\; \hat{r}(\theta^*,\phi^*),
\label{eq:finalpred}
\end{equation}
i.e., the Section \ref{sec:method:constrainedfit} prior corrected by
the segmentation-gated GP residual. This per-pixel optimization and
inference is independent across target pixels and is trivially
parallelizable.

\begin{figure}[!t]
\centering
\includegraphics[width=\columnwidth]{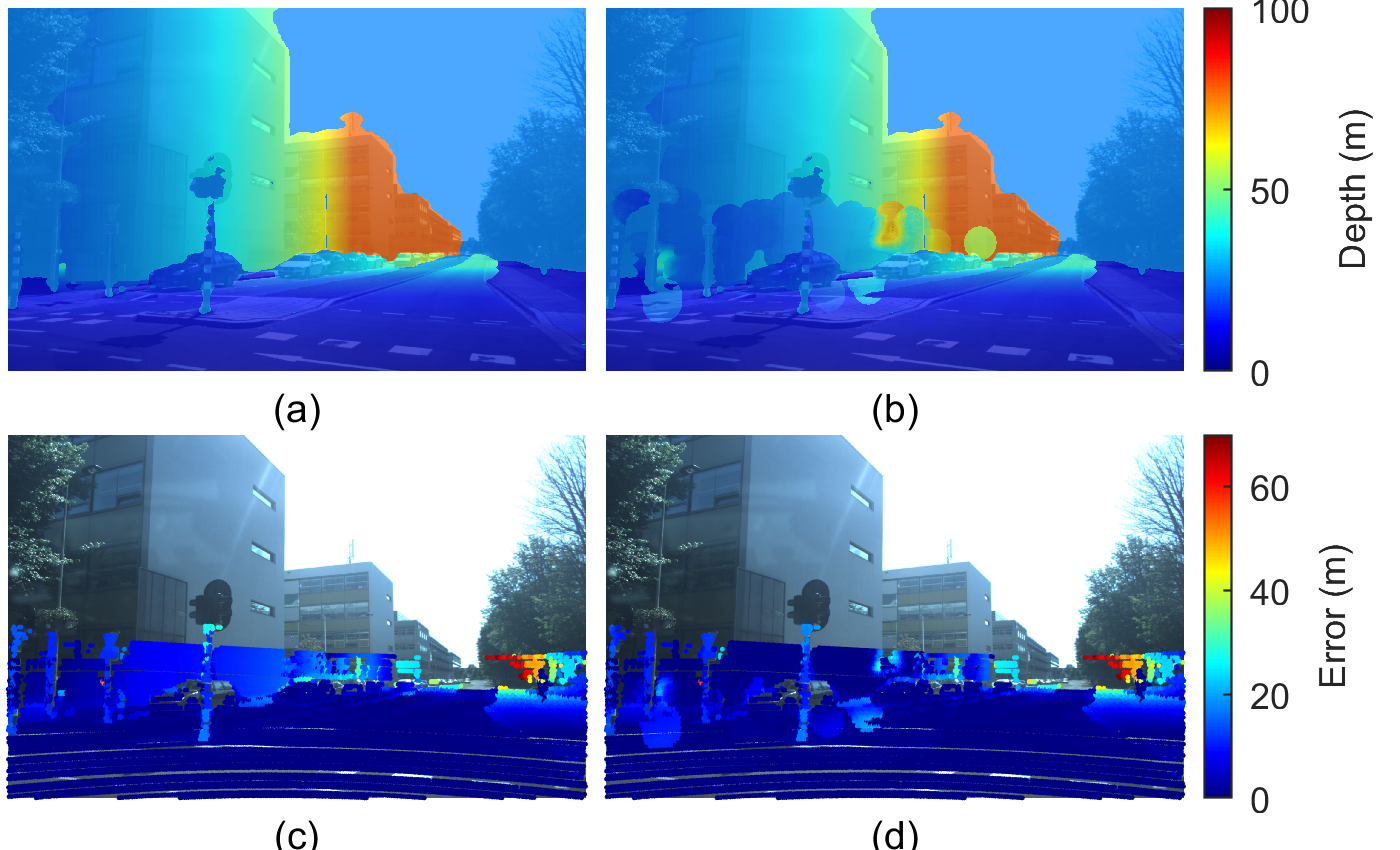}
\caption{Whole-image depth and error for a representative frame.
Top: (a) piecewise-parametric prior $\hat{Z}_{\mathrm{prior}}$ and
(b) final depth $\hat{Z}_{\mathrm{final}}$ after segmentation-gated GP
residual correction \eqref{eq:finalpred}. Bottom: absolute error with
respect to the LiDAR ground truth at pixels where it is defined
(Section~\ref{sec:experiments:eval}) for (c) the prior and (d) the
final depth. Each row shares one color scale.}
\label{fig:wholeimage-depth}
\end{figure}

Fig.~\ref{fig:wholeimage-depth} shows the prior and the final depth for
a representative frame, together with their absolute errors with
respect to the LiDAR ground truth.

\section{Experiments}
\label{sec:experiments}

We evaluate PhyMulti3D in two ways: (i) by its depth estimation error
against dense LiDAR ground truth
(Section~\ref{sec:experiments:quantitative}), for two sparse-input
modalities, automotive radar and spatially subsampled LiDAR; and (ii) by
its downstream novel-view synthesis performance when its depth
conditions the GEN3C video diffusion model
(Section~\ref{sec:experiments:quantitative_NVS}). We first describe the
dataset, evaluation settings, and comparison methods. Ablation and
robustness studies are presented in Section~\ref{sec:ablation}.

\subsection{Dataset and Evaluation Settings}
\label{sec:experiments:setup}

We evaluate PhyMulti3D on the View of Delft dataset~\cite{palffy2022view}, which provides calibrated and
temporally aligned camera, automotive-radar, and LiDAR measurements.
We evaluate on 50 randomly selected scenes, and all methods and
experiments use this same set.
The RGB image and one sparse range modality are supplied to the method,
while the denser LiDAR scan is used only to construct the evaluation
reference described in Section~\ref{sec:experiments:eval}. No scene-specific
model is trained: the semantic segmentation network is used with fixed
pretrained weights, and all geometric filtering, fitting, and Gaussian
process (GP) operations use the fixed parameters reported in
Section~\ref{sec:method}. The only dataset-level quantities are the
pixel-wise depth statistics of Section~\ref{sec:method:prefilter},
which are computed from the training data and exclude the evaluated
scenes.

We consider the following input configurations:
\begin{itemize}
\item \emph{Radar input}: we use the dataset's 3-scan radar point
clouds, in which the last three radar scans are accumulated in the
coordinate frame of the most recent scan, and project them into the
camera image as the sparse range measurements. 
\item \emph{Sparse-LiDAR input}: points are spatially subsampled from
the LiDAR scan before projection, providing a less noisy sparse-input
setting while retaining the same reconstruction pipeline. We randomly
retain 1000 LiDAR points in each of the 50 evaluated scenes.
\end{itemize}

For depth estimation, we compare against RadarCamDepth~\cite{li2024radarcam},
CompletionFormer~\cite{zhang2023completionformer}, and the depth
estimator of~\cite{javadi2026single}, a local angular-domain GP applied
to the sparse measurements with a flat prior, which we refer to as the
flat-prior local GP. For RadarCamDepth and CompletionFormer, we use the
original pretrained weights released by their authors, trained on radar
and LiDAR data, respectively.
All methods receive the same sparse input and are evaluated on the same
scenes.

\subsubsection{Evaluation Protocol}
\label{sec:experiments:eval}

We project the co-registered high-resolution LiDAR scan into the image
to form a dense ground-truth depth map. If multiple returns project to
the same pixel, we retain the nearest return:
\begin{equation}
\begin{aligned}
Z_{\mathrm{gt}}(u,v) = \min \{\, z : {} & (u',v',z) \in \mathrm{LiDAR},\\
& (u',v') \text{ rounds to } (u,v) \,\}.
\end{aligned}
\label{eq:gtmap}
\end{equation}
Across the evaluated scenes, the ground-truth depth spans
$1.1$--$108.3$ m. At each valid ground-truth pixel, the absolute depth
error is
\begin{equation}
e(u,v)=\bigl|\hat{Z}_{\mathrm{final}}(u,v)-Z_{\mathrm{gt}}(u,v)\bigr|.
\label{eq:errdef}
\end{equation}
All methods are evaluated using mean absolute error (MAE) at the valid
pixels of this deduplicated dense-LiDAR reference map. For scene $s$,
let $\Omega_{\mathrm{gt}}^{(s)}$ denote this set and let
$N_{\mathrm{gt}}^{(s)}=|\Omega_{\mathrm{gt}}^{(s)}|$. Using the
per-pixel absolute error from \eqref{eq:errdef}, the scene-level MAE is
\begin{equation}
\operatorname{MAE}_s
=\frac{1}{N_{\mathrm{gt}}^{(s)}}
  \sum_{(u,v)\in\Omega_{\mathrm{gt}}^{(s)}} e_s(u,v).
\label{eq:experiment:mae}
\end{equation}
The value reported in Table~\ref{tab:main-results} is the arithmetic
mean of $\operatorname{MAE}_s$ over the 50 evaluated scenes. Thus,
each distinct reference pixel contributes once to its scene-level
score, regardless of how many LiDAR returns project to that pixel, and
each scene contributes equally to the final reported mean.

Next, we additionally evaluate NVS performance when integrating the PhyMulti3D physics-guided depth reconstruction framework. We use the camera metadata provided with each VoD sequence to define the target camera trajectory for NVS. For each evaluated scene, its frame is used as the reference image, and the recorded camera poses that follow it within its sequence define the target viewpoints. For every method, the estimated or reconstructed geometry is converted into a colored 3D point cloud and rendered along this trajectory to produce incomplete target-view frames, where disoccluded or unobserved regions remain empty. These rendered frames serve as the geometry-derived conditioning input to the GEN3C diffusion model~\cite{ren2025gen3c}. We keep this rendering and generation pipeline fixed across all experiments, so that differences in performance reflect the geometry source used to construct the conditioning frames. We evaluate the generated videos against the corresponding ground-truth frames using PSNR, SSIM, LPIPS~\cite{zhang2018unreasonable}, FID~\cite{heusel2017gans}, and temporal LPIPS.


We evaluate the following geometric conditioning strategies for the GEN3C model: The first one is the standard single-view vision-only setting, where GEN3C uses monocular depth estimated from the input RGB image by MoGe~\cite{wang2025moge}. The second is a multi-view vision-only setting, where $n$ RGB frames are uniformly sampled between the reference frame and the final target frame and provided to MASt3R~\cite{leroy2024grounding}. MASt3R reconstructs a unified point cloud in the coordinate frame of the starting image. It is worth noting that, since this point cloud is estimated from multiple RGB views, it may capture scene regions that are occluded in the initial frame but become visible in subsequently selected views. This makes it a particularly challenging baseline, as it benefits from additional scene information unavailable in the initial view. The third is the single-view multimodal setting in our recent work \cite{javadi2026single}, where the same input RGB image is combined with synchronized sparse range measurements. The last is our proposed PhyMulti3D framework. 


\subsection{Numerical Results on Depth Reconstruction}
\label{sec:experiments:quantitative}

\subsubsection{3-Scan Radar Input}

\begin{figure}[t]
\centering
\includegraphics[width=\columnwidth]{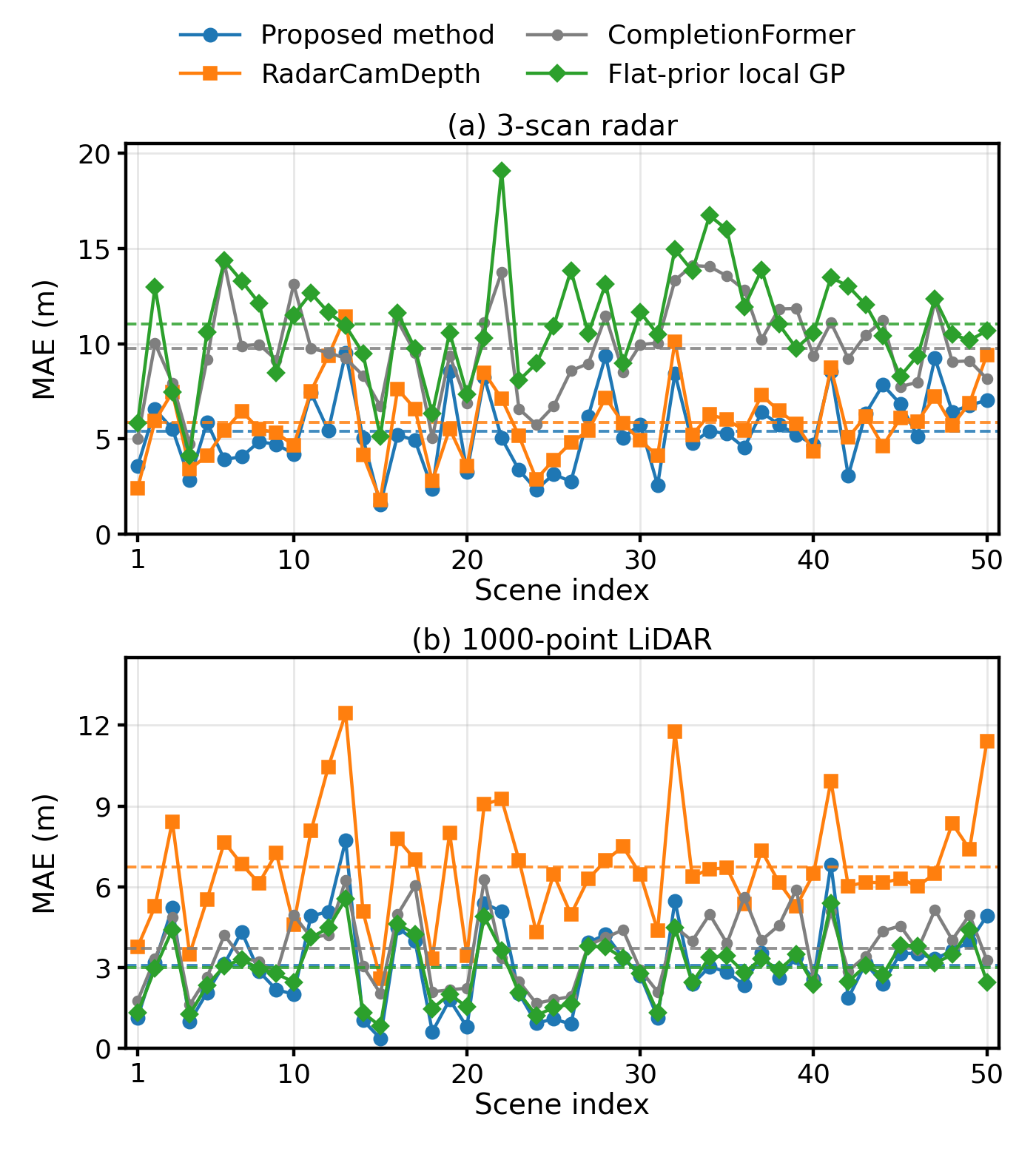}
\caption{Per-scene MAE of the proposed method, RadarCamDepth,
CompletionFormer, and the flat-prior local GP of~\cite{javadi2026single}
across the same 50 View of Delft scenes for (a) 3-scan automotive radar
and (b) 1000 randomly subsampled LiDAR points per scene. Dashed
horizontal lines indicate the mean MAE of each method
(Table~\ref{tab:main-results}).}
\label{fig:scene-mae-comparison}
\end{figure}

We evaluate first the depth reconstruction performance of all methods using 3-scan radar input on the same 50 scenes.
The proposed method achieves the lowest mean MAE, $5.42$ m, compared
with $5.87$ m for RadarCamDepth, $9.75$ m for CompletionFormer, and
$11.02$ m for the flat-prior local GP (Table~\ref{tab:main-results}).
These values correspond to mean-MAE reductions of $7.7\%$, $44.4\%$,
and $50.9\%$, respectively.
In the scene-wise comparison, the proposed method has lower MAE than
RadarCamDepth in 36 of the 50 scenes, CompletionFormer in 49 scenes,
and the flat-prior local GP in all 50 scenes. It achieves the lowest
MAE across all methods in 35 scenes (Fig.~\ref{fig:scene-mae-comparison}(a)).

\begin{table}[t]
\caption{Mean depth-completion MAE (m) across the same 50 View of
Delft scenes for 3-scan radar input and 1000 randomly subsampled LiDAR
points per scene. Lower is better; the best value in each column is in
bold.}
\label{tab:main-results}
\centering
\small
\setlength{\tabcolsep}{4pt}
\renewcommand{\arraystretch}{1.1}
\begin{tabular}{lcc}
\hline
Method & 3-scan radar & 1000-pt LiDAR \\
\hline
Proposed method & \textbf{5.42} & 3.08 \\
RadarCamDepth~\cite{li2024radarcam} & 5.87 & 6.72 \\
CompletionFormer~\cite{zhang2023completionformer} & 9.75 & 3.72 \\
Flat-prior local GP~\cite{javadi2026single} & 11.02 & \textbf{3.00} \\
\hline
\end{tabular}
\end{table}

\begin{table*}[t]
\caption{
Quantitative comparison of novel-view synthesis performance on the View of Delft dataset using different geometric conditioning strategies for GEN3C. We evaluate single-view and multi-view vision-only baselines against single-view multimodal approaches incorporating sparse radar measurements. All methods use the same target camera trajectories and are evaluated against ground-truth views. Best results are highlighted in bold.
}
    \label{tab:sensing_budget_ablation}
    \centering
    \resizebox{0.85\linewidth}{!}{%
    \begin{tabular}{llccccc}
        \toprule
        Experiment &
        Input budget &
        $\mathrm{PSNR}\,\uparrow$ &
        $\mathrm{SSIM}\,\uparrow$ &
        $\mathrm{LPIPS}\,\downarrow$ &
        $\mathrm{FID}\,\downarrow$ &
        $\mathrm{t\mbox{-}LPIPS}\,\downarrow$ \\
        \midrule
        \multicolumn{7}{l}{\textit{Single-view vision-only}} \\
        GEN3C + MoGe & $1$ RGB view & 12.445 & 0.454 & 0.595 & 163.803 & 0.122 \\
        \addlinespace[3pt]
        \midrule
        \addlinespace[3pt]
        \multicolumn{7}{l}{\textit{Multi-view vision-only with MASt3R}} \\
        MASt3R + GEN3C & $5$ RGB views & 13.828 & 0.472 & 0.506 & 118.560 & 0.064 \\
        MASt3R + GEN3C & $10$ RGB views & 14.028 & 0.476 & 0.495 & 111.257 & 0.061 \\
        \addlinespace[3pt]
        \midrule
        \addlinespace[3pt]
        \multicolumn{7}{l}{\textit{Single-view vision with sparse range measurements}} \\
        Flat-prior local GP + GEN3C \cite{javadi2026single} & $1$ RGB view $+$ 0.045\% radar$^{\dagger}$ & 15.250 & \textbf{0.509} & 0.410 & 71.800 & 0.061 \\
        PhyMulti3D + GEN3C (ours) & $1$ RGB view $+$ 0.045\% radar$^{\dagger}$ & \textbf{15.280} & 0.507 & \textbf{0.403} & \textbf{67.510} & \textbf{0.047} \\
        \bottomrule
    \end{tabular}%
    }

    \vspace{3pt}
    \begin{minipage}{0.85\linewidth}
    \footnotesize
    $^{\dagger}$Radar density, defined as the total number of radar points divided by the number of image pixels.
    \end{minipage}
\end{table*}

\subsubsection{1000-Point LiDAR Input}

We next replace the radar returns with 1000 points randomly subsampled
from the LiDAR scan of each scene. As reported in
Table~\ref{tab:main-results}, the proposed method achieves a
mean MAE of $3.08$ m, compared with $6.72$ m for RadarCamDepth and
$3.72$ m for CompletionFormer. These values correspond to mean-MAE
reductions of $54.2\%$ and $17.3\%$, respectively. The lower errors
than in the radar experiment are consistent with the greater depth
accuracy of the sparse LiDAR measurements.

In the scene-wise comparison, the proposed method has lower MAE than
RadarCamDepth in all 50 scenes, CompletionFormer in 39 scenes, and the
flat-prior local GP in 30 scenes, and it attains the lowest MAE across
all four methods in 30 scenes, compared with 17 for the flat-prior local
GP and 3 for CompletionFormer (Fig.~\ref{fig:scene-mae-comparison}(b)).
Its mean MAE is comparable to that of the flat-prior local GP ($3.08$
versus $3.00$ m). This small difference in the mean is a consequence of
the global prefilter, which is designed to suppress radar multipath and
ghost returns and, on this cleaner input, also removes some valid
measurements: without it, the proposed method attains $2.88$ m, the
lowest mean MAE in this setting. On radar, the same filter reduces the
MAE from $8.01$ to $5.42$ m (Section~\ref{sec:ablation:components}), a
trade-off that favors the noisy sensing conditions targeted in this
work.

\subsection{Numerical Results on Novel View Synthesis}
\label{sec:experiments:quantitative_NVS}

We subsequently evaluate how the proposed geometric conditioning provided by PhyMulti3D translates into improved NVS performance of the GEN3C video diffusion model compared to the conditioning baselines described above. The single-view MoGe baseline gives the weakest results, reflecting the difficulty of constructing reliable target-view conditioning frames from monocular depth alone. In contrast, our multimodal reconstruction substantially improves generation quality even at extreme sparsity. At $0.045\%$ radar density, our method improves PSNR and SSIM over the MoGe baseline by $22.8\%$ and $11.7\%$, respectively, while reducing LPIPS, FID, and temporal LPIPS by $32.3\%$, $58.8\%$, and $61.5\%$. 

The multi-view MASt3R results show that additional RGB observations improve image-only reconstruction, as the number of views increases from $n=5$ to $n=10$. However, the gain from additional RGB views remains smaller than the gain from sparse metric range measurements. Compared with the strongest MASt3R setting using ten RGB views, our single-view setting with $0.045\%$ radar density improves PSNR by $8.9\%$ and SSIM by $6.5\%$, while reducing LPIPS and FID by $18.6\%$ and $39.3\%$, respectively. This suggests that the advantage of our method does not stem merely from incorporating additional observations, but rather from judiciously leveraging the complementary information provided by direct metric range measurements to resolve geometric ambiguities in a physics-guided manner.

Finally, compared with our recent multimodal approach~\cite{javadi2026single} under the same $0.045\%$ radar budget, PhyMulti3D attains comparable PSNR and SSIM ($15.28$ versus $15.25$, and $0.507$ versus $0.509$; Table~\ref{tab:sensing_budget_ablation}), while reducing LPIPS, FID, and temporal LPIPS by $1.7\%$, $6.0\%$, and $23.0\%$, respectively, with the largest improvement in temporal LPIPS. 


These results reinforce the central conclusion that reliable metric geometry is critical for diffusion-based novel-view synthesis, and that sparse multimodal range sensing along with physics-guided radar--camera geometric association constitute a more effective source of geometric conditioning than vision-only alternatives in this setting.

\subsection{Computational Cost}
\label{sec:experiments:runtime}

After semantic segmentation, local filtering and geometric fitting
can be performed independently across segments, while localized GP
predictions can be computed independently for each target pixel.
Thus, both stages are amenable to parallelization. Furthermore,
limiting the number of retained GP neighbors to $M_{\max}=10$
bounds the size of each local covariance system, so that the per-pixel cost does not grow with the number of measurements.

\section{Ablation and Robustness Studies}
\label{sec:ablation}

This section first isolates the contribution of each component of
PhyMulti3D (Section~\ref{sec:ablation:components}), then evaluates how
the method responds to controlled corruption of its sparse input
(Section~\ref{sec:ablation:robustness}), and finally studies the global
prefilter, showing that, as a coarse first-stage filter, it can be
built from little or no training data
(Section~\ref{sec:ablation:prefilter}).

\subsection{Component Ablation}
\label{sec:ablation:components}

To quantify the contribution of each component, we remove one component
at a time from the full method and evaluate the result on the 50
evaluation scenes with 3-scan radar input
(Table~\ref{tab:ablation:components}).

\begin{table}[t]
\caption{Component ablation with 3-scan radar input over the 50
evaluation scenes. Each of the upper rows removes one component from
the full method; without the geometric prior, the method reduces to the
flat-prior local GP of~\cite{javadi2026single}. The lower two rows compare the geometric prior alone,
without GP correction, with and without the positivity constraint.}
\label{tab:ablation:components}
\centering
\small
\renewcommand{\arraystretch}{1.1}
\begin{tabular}{lc}
\hline
Variant & MAE (m) \\
\hline
Full PhyMulti3D & \textbf{5.42} \\
w/o global prefilter & 8.01 \\
w/o geometric prior (flat-prior local GP) & 11.02 \\
w/o segmentation gate & 5.64 \\
\hline
\multicolumn{2}{l}{\textit{Geometric prior only (no GP correction)}} \\
with positivity constraint & 5.89 \\
without positivity constraint & 6.20 \\
\hline
\end{tabular}
\end{table}

The geometric prior has the largest effect: replacing it with a flat
prior, which reduces the method to the flat-prior local GP
of~\cite{javadi2026single}, roughly doubles the MAE from $5.42$ to
$11.02$ m, indicating that the GP alone cannot compensate for the
sparsity and noise of radar measurements. Removing the global prefilter
increases the MAE to $8.01$ m, showing that multipath and ghost returns
that reach the local stages substantially degrade both the geometric
fits and the residual correction. The GP residual correction reduces
the error of the geometric prior from $5.89$ to $5.42$ m. Removing the
segmentation gate, so that each pixel is corrected by all nearby
measurements regardless of their segment, increases the MAE to
$5.64$ m: an ungated GP still improves on the prior, but measurements
from neighboring objects offset part of the gain. Finally, fitting the
planes without the positivity constraint increases the MAE of the
geometric prior from $5.89$ to $6.20$ m.

\subsection{Robustness to Input Corruption}
\label{sec:ablation:robustness}

We next evaluate how the method responds to two forms of sparse-depth
corruption: distributed measurement noise and gross outliers resembling
multipath or ghost returns. We use sparse LiDAR rather than radar as
input for these studies because its measurements are accurate enough to
serve as a clean starting point, so that the injected corruption is the
only source of error being varied. For each of the
50 evaluation scenes of Section~\ref{sec:experiments:setup}, we randomly subsample 1000 LiDAR points as sparse
depth input; the uncorrupted input serves as the baseline in both
studies. All configurations are scored against the dense LiDAR
reference using the per-pixel MAE defined in
Section~\ref{sec:experiments:eval}. The experiments assess how the
physics-guided geometric priors and robust filters behave as measurement
reliability decreases.

\subsubsection{Sensitivity to Gaussian Measurement Noise}

In the first study, we add zero-mean Gaussian noise independently to
the depth of each sparse LiDAR point,
\begin{equation}
\tilde{z}_i=z_i+\eta_i,
\qquad \eta_i\sim\mathcal{N}(0,\sigma_n^2),
\label{eq:ablation:gaussian}
\end{equation}
where $\sigma_n^2$ is the noise variance and $\sigma_n$ is its standard
deviation.

Table~\ref{tab:ablation:gaussian} reports the MAE for each tested noise
level. The error increases
monotonically with the noise variance, from $3.08$ m without injected
noise to $7.23$ m at a variance of $200\,\mathrm{m}^2$. This trend is
expected because Gaussian perturbations affect all measurements rather
than forming a small set of isolated returns that can be removed by
local consistency checks. Nevertheless, the method continues to
produce a dense estimate under every tested noise level, with gradual
rather than abrupt degradation.

\begin{table}[t]
\caption{Robustness to Gaussian noise added to 1000 randomly sampled
LiDAR points in each of 50 scenes.}
\label{tab:ablation:gaussian}
\centering
\renewcommand{\arraystretch}{1.1}
\begin{tabular}{c|c|c}
\hline
$\sigma_n^2$ ($\mathrm{m}^2$) & $\sigma_n$ (m) & MAE (m) \\
\hline
0   & 0.00  & 3.08 \\
25  & 5.00  & 4.87 \\
50  & 7.07  & 5.71 \\
100 & 10.00 & 6.50 \\
200 & 14.14 & 7.23 \\
\hline
\end{tabular}
\end{table}

\subsubsection{Robustness to Multipath- and Ghost-Like Outliers}

The second study tests robustness to sparse but severe corruption. We
randomly select a prescribed fraction of the 1000 input points and add
a positive depth bias between 30 and 50 m, thereby producing returns
that are grossly displaced from their original surfaces. The corrupted
fraction is varied from 10\% to 80\%, while the remaining points retain
their original LiDAR depths. Results are reported in
Table~\ref{tab:ablation:outliers}.

The MAE changes only slightly for moderate outlier ratios: it rises
from $3.08$ m to $3.31$ m as the corrupted fraction increases from
0\% to 30\%. This behavior indicates that the global and group-specific
consistency checks remove a substantial portion of isolated,
large-bias measurements before geometric fitting and GP correction.
The degradation becomes more pronounced when corrupted measurements
approach or exceed half of the sparse input, reaching $4.38$ m at
50\%, $5.43$ m at 60\%, and $9.91$ m at 80\%. At these extreme ratios,
the corrupted points can dominate local neighborhoods or form
internally consistent groups, reducing the amount of reliable evidence
available for both the geometric prior and residual correction.

\begin{table}[t]
\caption{Robustness to large positive depth biases applied to a random
fraction of 1000 sparse LiDAR points in each of 50 scenes.}
\label{tab:ablation:outliers}
\centering
\renewcommand{\arraystretch}{1.1}
\begin{tabular}{c|c}
\hline
Biased input points (\%) & MAE (m) \\
\hline
0  & 3.08 \\
10 & 3.11 \\
20 & 3.20 \\
30 & 3.31 \\
40 & 3.67 \\
50 & 4.38 \\
60 & 5.43 \\
70 & 6.97 \\
80 & 9.91 \\
\hline
\end{tabular}
\end{table}

Overall, the two studies expose complementary behavior. Distributed
Gaussian noise produces steady degradation because every sparse
measurement becomes less accurate, whereas the explicit filtering and
robust fitting stages substantially limit the effect of gross outliers
while a sufficiently large set of uncorrupted measurements remains.

\subsection{A Study of the Global Prefilter}
\label{sec:ablation:prefilter}

The global prefilter is a coarse first stage: it only needs to remove
grossly implausible measurements, while finer, scene-dependent
inconsistencies are handled by the local checks of
Section~\ref{sec:method:localoutliers}. It therefore does not require
extensive training data. All preceding experiments compute its
pixel-wise statistics (Section~\ref{sec:method:prefilter}) from all
available training data; Table~\ref{tab:ablation:prefilter} shows that
far fewer frames suffice. With $N=100$ randomly selected frames, the
radar MAE is $5.50\pm0.05$ m over five random draws, within $0.08$ m of
the statistics computed from all training data ($5.42$ m).

\begin{table}[t]
\caption{Radar MAE with the global prefilter computed from $N$ randomly
selected training frames, and with the data-free ground-plane filter ($N=0$).
For $N\le100$, values are the mean $\pm$ standard deviation over five
random draws.}
\label{tab:ablation:prefilter}
\centering
\small
\renewcommand{\arraystretch}{1.1}
\begin{tabular}{lcc}
\hline
Number of training frames $N$ & Draws & MAE (m) \\
\hline
0 (ground-plane filter) & -- & 5.68 \\
10 & 5 & $5.65\pm0.16$ \\
50 & 5 & $5.63\pm0.17$ \\
100 & 5 & $5.50\pm0.05$ \\
500 & 1 & 5.44 \\
all (8{,}632) & 1 & \textbf{5.42} \\
\hline
\end{tabular}
\end{table}

\begin{figure}[t]
\centering
\includegraphics[width=\columnwidth]{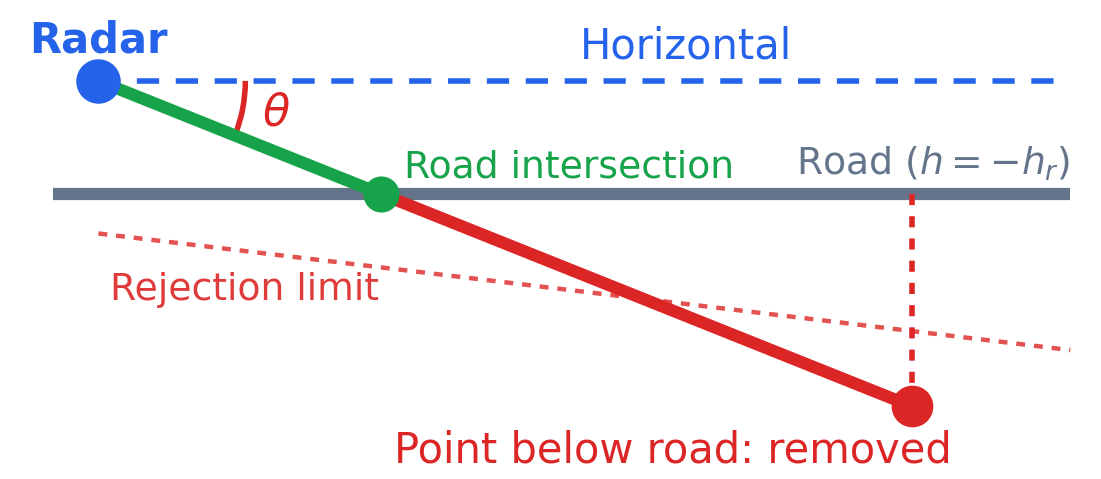}
\caption{Ground-plane filter (schematic side view, not to scale). A radar
ray pointing below the horizontal reaches the road surface first, so a
measurement reported beyond this intersection, below the road, cannot
originate from a real surface; such returns typically arise from
multipath reflections. Points below the rejection limit
\eqref{eq:heightfilter}, which lies $\Delta h$ below the road and
descends by $r\tan\epsilon$ with range, are removed.}
\label{fig:heightfilter}
\end{figure}

As a data-free alternative, we also evaluate a ground-plane filter derived
from the radar's mounting geometry (Fig.~\ref{fig:heightfilter}).
Multipath reflections off the road surface appear below the ground,
where no real surface can exist. We
therefore remove every radar point whose height $h$ in the radar frame
satisfies
\begin{equation}
h < -h_{\mathrm{r}} - \Delta h - r\tan\epsilon,
\label{eq:heightfilter}
\end{equation}
where $h_{\mathrm{r}}\approx0.55$ m is the approximate mounting height of
the radar behind the front bumper, $\Delta h=0.3$ m is a fixed tolerance
below the road surface, $r$ is the horizontal range of the point, and
$\epsilon=1.5^\circ$ is the elevation resolution of the
radar~\cite{palffy2022view}, which accounts for the growth of the height
uncertainty with range. The filter assumes an approximately flat road in
front of the vehicle and requires no training data. It reduces the MAE
from $8.01$ m without prefiltering (Table~\ref{tab:ablation:components})
to $5.68$ m, close to the $5.42$ m obtained with the full statistics. As a first-stage filter, the global prefilter can thus be
built from a small calibration set, or even from the sensor geometry
alone, with little loss in accuracy.

\section{Conclusion}
\label{sec:conclusion}

We presented PhyMulti3D, a training-free, physics-guided framework for dense depth reconstruction and diffusion-based novel-view synthesis from a single RGB image and sparse radar or LiDAR measurements. Camera geometry and class-dependent surface assumptions define segment-wise priors, robust filtering selects reliable measurements, and positivity constraints guarantee physically valid depths across each segment. A segmentation-gated local Gaussian process further refines these priors by modeling within-segment residual variations while confining each correction to its own segment.

Across 50 View of Delft scenes, PhyMulti3D achieves mean depth MAEs of 5.42 m with 3-scan radar input and 3.08 m with 1,000 randomly subsampled LiDAR points, outperforming RadarCamDepth and CompletionFormer in both settings. Moreover, integrating the recovered geometry into the pretrained GEN3C video diffusion model substantially improves novel-view synthesis from only a single RGB image and sparse radar measurements. Compared with single-view monocular depth conditioning, PhyMulti3D improves PSNR and SSIM by 22.8\% and 11.7\%, respectively, while reducing LPIPS, FID, and temporal LPIPS by 32.3\%, 58.8\%, and 61.5\%. Remarkably, it also outperforms a vision-only approach using ten RGB views, improving PSNR and SSIM by 8.9\% and 6.5\%, respectively, while reducing LPIPS and FID by 18.6\% and 39.3\%. These results highlight the importance of physics-guided multimodal geometry for accurate and temporally consistent diffusion-based novel-view synthesis under limited visual observations. Robustness experiments show gradual degradation under distributed measurement noise and strong resilience to gross outliers until they dominate the input, and a study of the global prefilter shows that this coarse first stage can be built from about 100 training frames, or even from the radar's mounting geometry alone, with little loss in accuracy.

The framework remains dependent on semantic segmentation quality and the suitability of planar or constant-depth geometric assumptions, while its pixel-wise statistical filtering assumes a fixed sensor configuration, although recalibration requires only a small set of frames. Future work will investigate temporally consistent reconstruction, adaptive scene statistics, more expressive geometric priors, and accelerated Gaussian process inference. Extending the evaluation to larger and more diverse sequences and challenging sensing conditions will further assess its generalization and effectiveness for multimodal 3D reconstruction and generative novel-view synthesis.

\appendices

\ifCLASSOPTIONcaptionsoff
  \newpage
\fi

\bibliographystyle{IEEEtran}
\bibliography{references}

@article{mildenhall2021nerf,
  title={{NeRF}: Representing scenes as neural radiance fields for view synthesis},
  author={Mildenhall, Ben and Srinivasan, Pratul P and Tancik, Matthew and Barron, Jonathan T and Ramamoorthi, Ravi and Ng, Ren},
  journal={Communications of the ACM},
  volume={65},
  number={1},
  pages={99--106},
  year={2021},
}

@inproceedings{wang2025moge,
  title={{MoGe}: Unlocking accurate monocular geometry estimation for open-domain images with optimal training supervision},
  author={Wang, Ruicheng and Xu, Sicheng and Dai, Cassie and Xiang, Jianfeng and Deng, Yu and Tong, Xin and Yang, Jiaolong},
  booktitle={IEEE/CVF Conference on Computer Vision and Pattern Recognition (CVPR)},
  pages={5261--5271},
  year={2025}
}

@inproceedings{leroy2024grounding,
  title={Grounding image matching in {3D} with {MASt3R}},
  author={Leroy, Vincent and Cabon, Yohann and Revaud, J{\'e}r{\^o}me},
  booktitle={European Conference on Computer Vision (ECCV)},
  pages={71--91},
  year={2024},
  organization={Springer}
}

@inproceedings{zhang2018unreasonable,
  title={The unreasonable effectiveness of deep features as a perceptual metric},
  author={Zhang, Richard and Isola, Phillip and Efros, Alexei A and Shechtman, Eli and Wang, Oliver},
  booktitle={IEEE Conference on Computer Vision and Pattern Recognition (CVPR)},
  pages={586--595},
  year={2018}
}

@inproceedings{heusel2017gans,
  title={{GANs} trained by a two time-scale update rule converge to a local {Nash} equilibrium},
  author={Heusel, Martin and Ramsauer, Hubert and Unterthiner, Thomas and Nessler, Bernhard and Hochreiter, Sepp},
  booktitle={Advances in Neural Information Processing Systems},
  volume={30},
  year={2017}
}

@inproceedings{ren2025gen3c,
  title={{GEN3C}: {3D}-informed world-consistent video generation with precise camera control},
  author={Ren, Xuanchi and Shen, Tianchang and Huang, Jiahui and Ling, Huan and Lu, Yifan and Nimier-David, Merlin and M{\"u}ller, Thomas and Keller, Alexander and Fidler, Sanja and Gao, Jun},
  booktitle={IEEE/CVF Conference on Computer Vision and Pattern Recognition (CVPR)},
  pages={6121--6132},
  year={2025}
}

@article{kerbl20233d,
  title={{3D} {Gaussian} splatting for real-time radiance field rendering},
  author={Kerbl, Bernhard and Kopanas, Georgios and Leimk{\"u}hler, Thomas and Drettakis, George},
  journal={ACM Transactions on Graphics},
  volume={42},
  number={4},
  pages={139:1--139:14},
  year={2023}
}

@article{gau2026active,
  author  = {Chi-Shiang Gau and Xingyu Chen and Wuqiong Zhao and Xinyu Zhang and Tara Javidi},
  title   = {Active sampling and {Gaussian} reconstruction for radio-frequency radiance field},
  journal = {IEEE Journal on Selected Areas in Information Theory},
  volume  = {7},
  pages   = {313--322},
  year    = {2026},
  doi     = {10.1109/JSAIT.2026.3688148}
}

@inproceedings{javadi2026single,
  author    = {Amirhosein Javadi and Chi-Shiang Gau and Konstantinos D. Polyzos and Tara Javidi},
  title     = {A single image and multimodality is all you need for novel view synthesis},
  booktitle = {ICLR 2026 Workshop on Multimodal Intelligence},
  year      = {2026},
  url       = {https://openreview.net/forum?id=cLTqNJPCVY}
}

@inproceedings{ma2018sparse,
  author    = {Fangchang Ma and Sertac Karaman},
  title     = {Sparse-to-dense: Depth prediction from sparse depth samples and a single image},
  booktitle = {IEEE International Conference on Robotics and Automation (ICRA)},
  year      = {2018}
}

@inproceedings{park2020nonlocal,
  author    = {Jinsun Park and Kyungdon Joo and Zhe Hu and Chi-Kuei Liu and In So Kweon},
  title     = {Non-local spatial propagation network for depth completion},
  booktitle = {European Conference on Computer Vision (ECCV)},
  year      = {2020}
}

@inproceedings{zhang2023completionformer,
  author    = {Youmin Zhang and Xianda Guo and Matteo Poggi and Zheng Zhu and Guan Huang and Stefano Mattoccia},
  title     = {{CompletionFormer}: Depth completion with convolutions and vision transformers},
  booktitle = {IEEE/CVF Conference on Computer Vision and Pattern Recognition (CVPR)},
  year      = {2023}
}

@inproceedings{lin2020depth,
  author    = {Juan-Ting Lin and Dengxin Dai and Luc {Van Gool}},
  title     = {Depth estimation from monocular images and sparse radar data},
  booktitle = {IEEE/RSJ International Conference on Intelligent Robots and Systems (IROS)},
  year      = {2020}
}

@inproceedings{long2021radar,
  author    = {Yunfei Long and Daniel Morris and Xiaoming Liu and Marcos Castro and Punarjay Chakravarty and Praveen Narayanan},
  title     = {Radar-camera pixel depth association for depth completion},
  booktitle = {IEEE/CVF Conference on Computer Vision and Pattern Recognition (CVPR)},
  year      = {2021}
}

@inproceedings{singh2023depth,
  author    = {Akash Deep Singh and Yunhao Ba and Ankur Sarker and Howard Zhang and Achuta Kadambi and Stefano Soatto and Mani Srivastava and Alex Wong},
  title     = {Depth estimation from camera image and {mmWave} radar point cloud},
  booktitle = {IEEE/CVF Conference on Computer Vision and Pattern Recognition (CVPR)},
  year      = {2023}
}

@inproceedings{li2024radarcam,
  author    = {Han Li and Yukai Ma and Yaqing Gu and Kewei Hu and Yong Liu and Xingxing Zuo},
  title     = {{RadarCam-Depth}: Radar-camera fusion for depth estimation with learned metric scale},
  booktitle = {IEEE International Conference on Robotics and Automation (ICRA)},
  pages     = {10665--10672},
  year      = {2024},
  doi       = {10.1109/ICRA57147.2024.10610929}
}

@article{li2024semanticguided,
  author  = {Zecheng Li and Yuying Song and Fuyuan Ai and Chunyi Song and Zhiwei Xu},
  title   = {Semantic-guided depth completion from monocular images and {4D} radar data},
  journal = {IEEE Transactions on Intelligent Vehicles},
  volume  = {9},
  number  = {9},
  pages   = {5606--5617},
  year    = {2024},
  doi     = {10.1109/TIV.2024.3355125}
}

@inproceedings{li2024sparsebeatsdense,
  author    = {Huadong Li and Minhao Jing and Jiajun Liang and Haoqiang Fan and Renhe Ji},
  title     = {Sparse beats dense: Rethinking supervision in radar-camera depth completion},
  booktitle = {European Conference on Computer Vision (ECCV)},
  year      = {2024}
}

@inproceedings{wang2025tacodepth,
  author    = {Yiran Wang and Jiaqi Li and Chaoyi Hong and Ruibo Li and Liusheng Sun and Xiao Song and Zhe Wang and Zhiguo Cao and Guosheng Lin},
  title     = {{TacoDepth}: Towards efficient radar-camera depth estimation with one-stage fusion},
  booktitle = {IEEE/CVF Conference on Computer Vision and Pattern Recognition (CVPR)},
  year      = {2025}
}

@article{palffy2022view,
  author  = {Andras Palffy and Ewoud Pool and Srimannarayana Baratam and Julian F. P. Kooij and Dariu M. Gavrila},
  title   = {Multi-class road user detection with {3+1D} radar in the {View-of-Delft} dataset},
  journal = {IEEE Robotics and Automation Letters},
  volume  = {7},
  number  = {2},
  pages   = {4961--4968},
  year    = {2022}
}

@inproceedings{xie2021segformer,
  author    = {Enze Xie and Wenhai Wang and Zhiding Yu and Anima Anandkumar and Jos{\'e} M. Alvarez and Ping Luo},
  title     = {{SegFormer}: Simple and efficient design for semantic segmentation with transformers},
  booktitle = {Advances in Neural Information Processing Systems},
  volume    = {34},
  pages     = {12077--12090},
  year      = {2021}
}

@inproceedings{gau2026multimodalgs,
  author    = {Chi-Shiang Gau and Konstantinos D. Polyzos and
               Athanasios Bacharis and Saketh Madhuvarasu and Tara Javidi},
  title     = {{3D} scene rendering with multimodal {Gaussian} splatting},
  booktitle = {Asilomar Conference on Signals, Systems, and Computers},
  pages     = {1480--1485},
  year      = {2025},
  doi       = {10.1109/IEEECONF67917.2025.11443659}
}

%





\end{document}